\pdfoutput=1
\documentclass[10pt,twocolumn,letterpaper]{article}

\usepackage[pagenumbers]{cvpr} %

\usepackage{booktabs}
\usepackage{array}
\newlength{\evalmethodwidth}
\newlength{\evaldatasetgap}
\newlength{\evaldatasetwidth}

\usepackage{algorithm}
\usepackage{multirow}
\usepackage[indLines=true]{algpseudocodex}

\usepackage{etoolbox}
\AtBeginDocument{%
  \setlength{\abovedisplayskip}{5pt plus 2pt minus 2pt}
  \setlength{\belowdisplayskip}{5pt plus 2pt minus 2pt}
  \setlength{\abovedisplayshortskip}{3pt plus 2pt minus 1pt}
  \setlength{\belowdisplayshortskip}{3pt plus 2pt minus 1pt}
}

\definecolor{cvprblue}{rgb}{0.21,0.49,0.74}
\usepackage[pagebackref,breaklinks,colorlinks,allcolors=cvprblue]{hyperref}
\usepackage{type1cm}   %
\usepackage{tikz}
\usetikzlibrary{arrows.meta, calc, positioning}

\definecolor{csBlue}{HTML}{0072B2}
\definecolor{csVerm}{HTML}{D55E00}
\definecolor{csGreen}{HTML}{009E73}
\definecolor{csPurple}{HTML}{CC79A7}
\definecolor{csPurpleD}{HTML}{9B4D87}
\definecolor{csGreenD}{HTML}{00664A}
\definecolor{csSky}{HTML}{56B4E9}
\definecolor{csInk}{HTML}{1A1A1A}
\definecolor{csMuted}{HTML}{555555}
\definecolor{csGray}{HTML}{8C8C8C}
\definecolor{csLight}{HTML}{D4D4D4}
\definecolor{csPanel}{HTML}{F5F5F5}
\colorlet{csBlueT}{csBlue!13}
\colorlet{csVermT}{csVerm!18}
\colorlet{csGreenT}{csGreen!15}
\colorlet{csGreenM}{csGreen!45}
\colorlet{csPurpleT}{csPurple!40}

\newcommand{\figT}{\fontsize{7}{8.4}\selectfont}
\newcommand{\figL}{\fontsize{6.5}{7.8}\selectfont}
\newcommand{\figS}{\fontsize{5.8}{6.9}\selectfont}
\newcommand{\figB}{\fontsize{4.8}{5.5}\selectfont}

\makeatletter
\newcommand{\figlink}[2]{%
  \ifdefined\hyperref{\hypersetup{linkcolor=.}\hyperref[#1]{#2}}\else#2\fi}
\newcommand{\figref}[1]{{\ifdefined\hypersetup\hypersetup{linkcolor=.}\fi\cref{#1}}}
\makeatother

\title{CryoSHARP: A Unified Gaussian Splatting Framework for Homogeneous and Heterogeneous Cryo-EM Reconstruction}

\author{
Dalal E. Aldossary\quad Omar Mena\quad Yousef Rajeh\quad Xukun Yuan\\
Andreas Naschberger\quad Ivan Viola\quad Dominik Engel\\[0.5em]
King Abdullah University of Science and Technology (KAUST), Thuwal, Saudi Arabia\\
{\tt\small firstname.lastname@kaust.edu.sa}\\
}

\begin{document}
\maketitle
\begin{abstract}
\vspace{-0.5mm}
Single-particle cryo-EM reconstructs 3D macromolecular structures from noisy 2D projection images. Homogeneous and heterogeneous reconstruction are conventionally treated as separate problems, each addressed by specialized models. We present CryoSHARP, a unified Gaussian-splatting framework for both settings. We represent the specimen with a discrete codebook of independent Gaussian mixtures, each optimized only on the particles assigned to it. Gaussians are allocated according to residual evidence: those whose residual gradients agree across disjoint image subsets are split, and a deferred relocation step repositions Gaussians located in the solvent region.
On four real EMPIAR datasets, CryoSHARP improves on CryoSplat at every Gaussian budget, and on the CryoBench heterogeneity benchmarks it ranks first or second on every dataset.

\end{abstract}
\vspace{-3mm}
\section{Introduction}
\label{sec:intro}

Single-particle cryo-electron microscopy (cryo-EM) reconstructs three-dimensional macromolecular structures from large collections of noisy two-dimensional particle images~\cite{scheres2012relion,punjani2017cryosparc}. These images may capture molecules in different conformational or compositional states, reflecting structural flexibility, molecular interactions, or stages of assembly. Resolving this heterogeneity is important both for recovering state-specific structural detail and for understanding the range of structures present in a sample. When distinct states are combined into a single reconstruction, their differences can be averaged out, obscuring features that distinguish them~\cite{punjani2021three,zhong2021cryodrgn}.

\begin{figure}[t]
  \vspace{-0mm}
  \centering
  \input{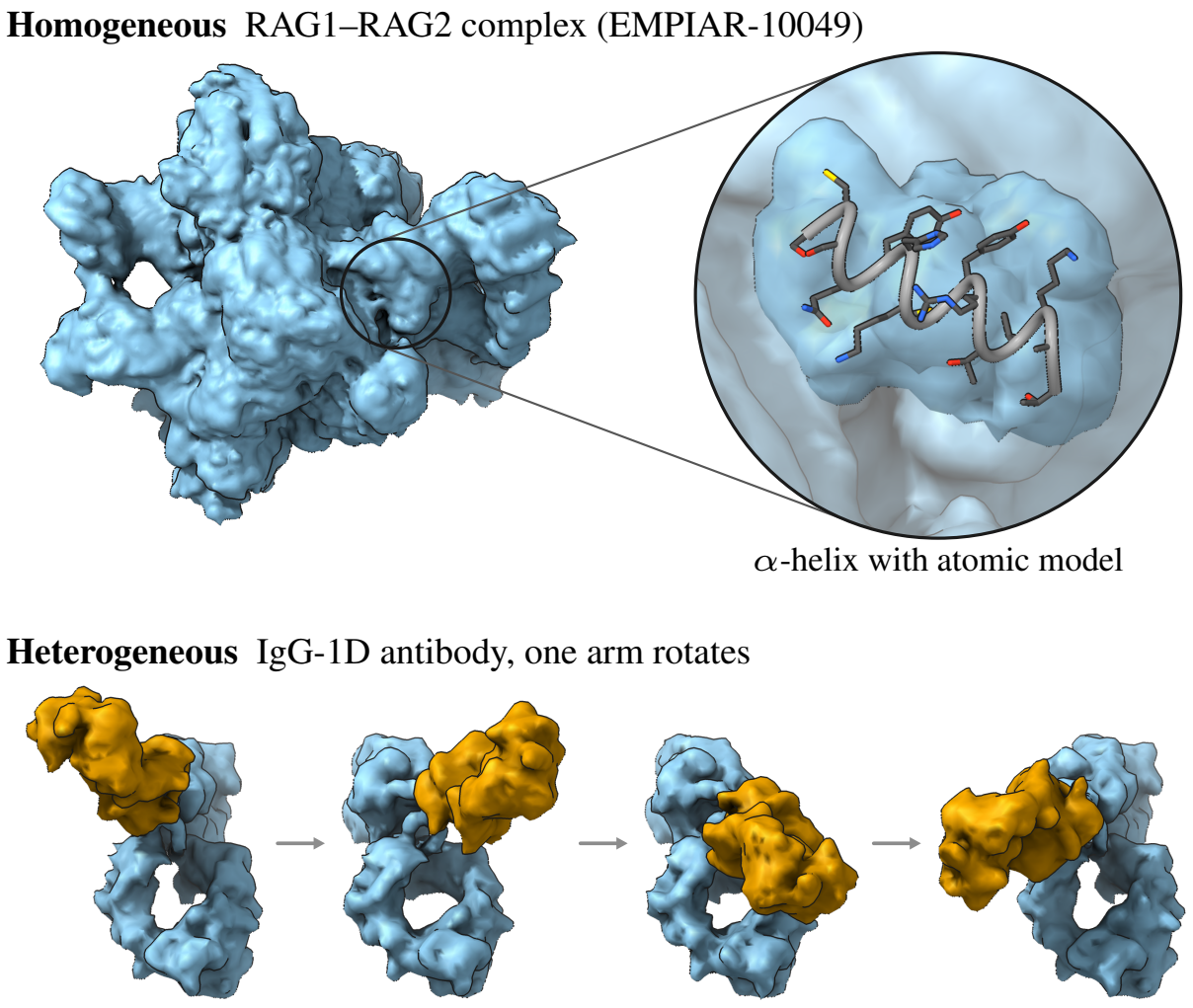}
  \vspace{-3mm}
  \caption{\textbf{CryoSHARP reconstructions in both settings.}}
  \label{fig:hero}
  \vspace{-2mm}
\end{figure}

Existing reconstruction approaches use voxel-based densities~\cite{scheres2012relion,punjani2017cryosparc}, neural fields~\cite{zhong2021cryodrgn}, and explicit Gaussian representations~\cite{chen2021deep,chen2026cryosplat}.
Across these representations, homogeneous reconstruction estimates a single density from the particle images, while heterogeneous reconstruction also models how structure varies across particles. Gaussian mixtures~\cite{chen2021deep,chen2026cryosplat} provide a common representation for both settings, with spatially localized primitives that can be optimized individually and projected analytically.

Reconstructing multiple states with explicit Gaussian mixtures requires two coupled decisions: which particles contribute to each density, and where additional Gaussian primitives are needed. Particle assignments depend on the current reconstructions, which are themselves fitted to those assignments. Within each mixture, resolving fine structural detail requires additional primitives, but their placement must distinguish unexplained molecular signal from residual noise. Relocating primitives too early can also remove capacity from regions where molecular density is still forming. These considerations motivate jointly estimating particle assignments and independent densities, while using residual evidence to guide splitting and delaying relocation until the density has stabilized.

We propose CryoSHARP (\cref{fig:hero}), a Gaussian-splatting framework for fixed-pose homogeneous and heterogeneous cryo-EM reconstruction. CryoSHARP represents each discrete structural state with a separate Gaussian mixture. Following codebook-based approaches to heterogeneous reconstruction~\cite{gao2026cryokraqen}, it alternates particle-to-state assignment with optimization of the assigned mixture.
Each mixture is fitted only to its assigned particles and shares no parameters with the other mixtures. Homogeneous reconstruction is the single-mixture case, allowing both settings to use the same reconstruction procedure.

To allocate Gaussian capacity, CryoSHARP scores primitives using the consistency of residual gradients across particle images and prefers splitting primitives with stronger evidence of unresolved structure.
It also estimates the region occupied by the molecule from the evolving reconstruction and defers relocation until a Gaussian remains outside this region without sufficient residual evidence across several iterations.
Such Gaussians are relocated to supported regions with residual evidence or removed when no suitable destination remains. Together, these mechanisms guide where additional capacity is introduced and which primitives are retained, rather than relying on a prescribed growth budget alone.
In summary, our contributions are:
\begin{itemize}
    \item \textbf{A unified reconstruction framework} that combines particle-to-state assignment with independent Gaussian mixtures for discrete structural states, with homogeneous reconstruction as the single-state case.

    \item \textbf{Evidence-guided allocation and retention of Gaussian primitives} through residual-guided splitting and deferred, support-aware relocation and deletion.

    \item \textbf{Benchmark reconstruction quality} that improves on CryoSplat across the evaluated homogeneous datasets and ranks first or second on the evaluated CryoBench heterogeneous benchmarks.
\end{itemize}

\section{Related Work}
\label{sec:related}

\subsection{Homogeneous reconstruction}

Homogeneous reconstruction estimates a single consensus density
from particle images.
Voxel-based approaches, exemplified by RELION and
cryoSPARC~\cite{scheres2012relion,punjani2017cryosparc},
combine statistical estimation of discretized densities with
inference over particle orientations.
Learned representations provide a continuous alternative:
cryoDRGN~\cite{zhong2021cryodrgn} demonstrates homogeneous
reconstruction with a coordinate-based Fourier-space decoder
without a conformational latent variable.

Explicit Gaussian representations offer compact, spatially
localized primitives with analytical projections, as used by
CryoSplat~\cite{chen2026cryosplat} and GEM~\cite{qu2025gem}.
CryoSplat optimizes anisotropic Gaussians from random
initialization at fixed particle poses, using additive Gaussian
projection and contrast-transfer-function modulation.
Its optional densification splits every Gaussian to double the model size, and its authors report that the gradient magnitude used in scene reconstruction~\cite{kerbl20233d} is not a reliable indicator for selecting densification candidates in cryo-EM.
CryoSHARP extends explicit Gaussian reconstruction to homogeneous
and heterogeneous data within one framework, with a separate
Gaussian mixture for each structural state.
Rather than uniformly doubling all primitives, it selects
split candidates using residual-gradient consistency and
defers support-aware relocation or deletion until primitives
repeatedly lack evidence.

\subsection{Heterogeneous reconstruction}

Voxel-based statistical methods represent heterogeneity through
discrete class volumes or continuous structural variation.
Three-dimensional classification estimates a finite set of
densities together with particle-to-class
probabilities~\cite{scheres2012relion,punjani2017cryosparc}.
3D variability analysis models density variation in a linear
subspace~\cite{punjani2021three}, whereas RECOVAR~\cite{gilles2023recovar} combines
regularized covariance estimation with adaptive kernel
regression to reconstruct densities across a conformational
embedding.

Learned approaches model nonlinear heterogeneity through
latent-conditioned density representations.
cryoDRGN uses an image encoder and a coordinate-based density
decoder~\cite{zhong2021cryodrgn}, while cryoDRGN2~\cite{zhong2021cryodrgn2} and
cryoDRGN-AI~\cite{levy2025cryodrgnai} extend neural reconstruction to joint estimation of particle poses and structural variation.
Other approaches introduce structural organization:
3DFlex~\cite{punjani2023flex} learns deformations of a canonical voxel density,
and cryoSTAR~\cite{li2024cryostar} uses atomic-model-derived constraints to learn conformational embeddings before fitting a density decoder.
CryoHype~\cite{gu2026cryohype} instead uses a transformer hypernetwork to modulate the parameters of an implicit density representation for each particle image.

Gaussian-based heterogeneity models combine explicit geometry
with learned structural variation.
In e2gmm~\cite{chen2021deep}, a neural decoder maps latent coordinates to Gaussian parameters, allowing both positional and amplitude changes.
CryoSPIRE~\cite{shekarforoush2025cryospire} introduces learned part discovery and a hierarchical Gaussian representation with latent-conditioned part motions, local deformations, and occupancy changes.

Closest to our state-assignment formulation, CryoKRAQEN~\cite{gao2026cryokraqen} uses a triplane-based neural Fourier codebook. It compares pose-aligned codebook slices with particle images and converts their similarities into kernel-guided, temperature-annealed assignment weights. These weights combine codebook entries during reconstruction, while a triplet-margin loss regularizes their separation. CryoSHARP also uses a codebook, but each entry directly stores a complete, independently parameterized Gaussian density. Each particle is assigned to a single code and updates only that mixture. Because the densities share no parameters, Gaussian placement and capacity can evolve independently across codes.
\section{Method}
\label{sec:method}

\begin{figure*}[t]
  \vspace{-2mm}
  \centering
  \input{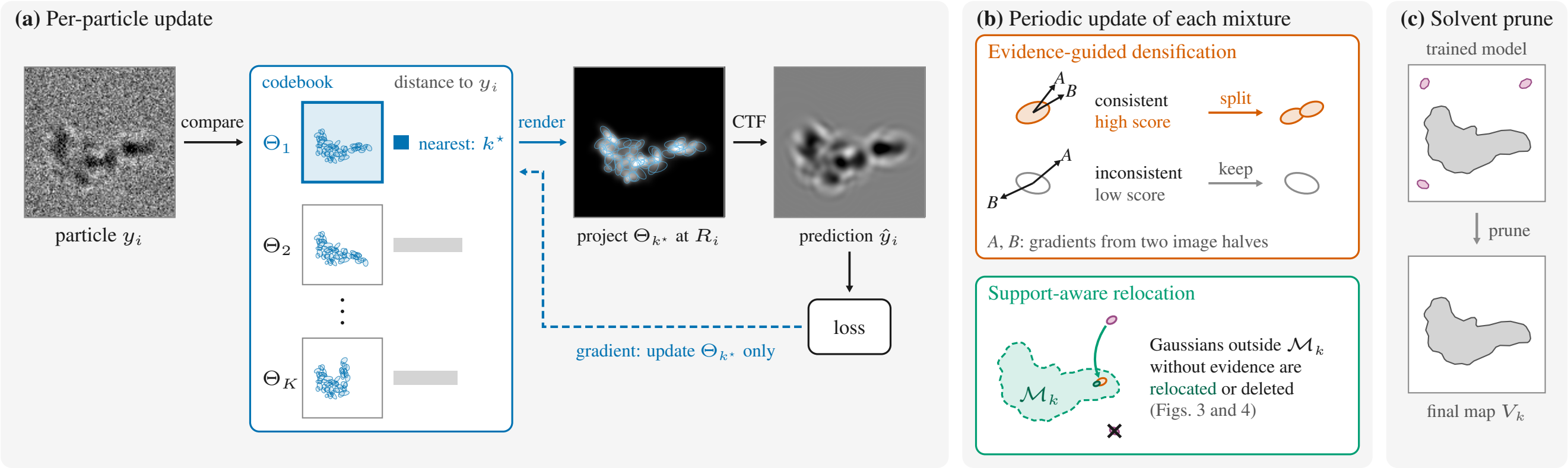}
  \vspace{-6mm}
  \caption{\textbf{Overview of CryoSHARP.}
  (a)~Each particle image $y_i$ is compared to every state in the codebook of $K$ Gaussian mixtures and assigned to the nearest state $k^\star$. Only this state is rendered at the particle pose, modulated by the CTF, compared with $y_i$, and updated.
  (b)~At scheduled events, Gaussians whose residual gradients are consistent across two image halves receive a high score and are split. Gaussians outside the support $\mathcal{M}_k$ that lack such evidence receive strikes and, after two strikes, are relocated next to a high-scoring Gaussian or deleted (\cref{fig:support,fig:relocation}).
  (c)~After training, a pruning step removes Gaussians disconnected from the main particle mass.}
  \label{fig:pipeline}
  \vspace{-3mm}
\end{figure*}

As shown in the pipeline figure (\cref{fig:pipeline}), CryoSHARP reconstructs one or more 3D densities from particle images $\{y_i\}_{i=1}^{N}$ with known poses $(R_i,t_i)$ and contrast transfer functions $\mathrm{CTF}_i$. The poses and CTF parameters come from a consensus refinement and remain fixed throughout training. The output is a codebook of $K$ Gaussian mixtures, each representing a complete, independently parameterized density. Setting $K=1$ gives homogeneous reconstruction, so both settings use the same representation and training procedure (\cref{alg:cryosharp}).

Training combines per-particle optimization with periodic changes to the Gaussian set. For each image, CryoSHARP selects the code whose projection best matches it (\cref{sec:assignment}), renders that mixture at the particle pose (\cref{sec:formation}), and updates only its parameters (\cref{sec:optimization}). To resolve additional detail, scheduled densification events split Gaussians selected by their residual-gradient consistency (\cref{sec:densification}). As the reconstruction develops, its estimated molecular support also guides the retention of primitives. Gaussians that remain outside this support without significant residual evidence at two consecutive checks are relocated to supported regions or removed when no suitable destination remains (\cref{sec:relocation}). These deletions can reduce the Gaussian count below the growth budget. After training, a final solvent prune uses each mixture's own map to remove remaining solvent Gaussians (\cref{sec:prune}).

{
\setlength{\textfloatsep}{0pt}
\setlength{\intextsep}{0pt}
\begin{algorithm}[t]
  \caption{CryoSHARP training}
  \label{alg:cryosharp}
  \small 
  \algrenewcommand{\algorithmicindent}{1em}
  \makeatletter
  \newcommand{\Notation}{%
    \algpx@endCodeCommand
    \algpx@drawInItem{\textbf{Notation:}}%
    \algpx@endCodeCommand
  }
  \makeatother
  \begin{algorithmic}[1]
    \Require images $\{y_i\}$ with poses $(R_i,t_i)$ and
      $\mathrm{CTF}_i$; codebook size $K$;
      densification events $\mathcal{E}_{\mathrm{d}}$;
      support checks $\mathcal{E}_{\mathrm{s}}$
    \Ensure Gaussian mixtures $\{\Theta_k\}_{k=1}^{K}$

 \Notation
\Statex $d_{ik}$: Fourier-slice distance from image $i$ to state $k$
  \Comment{(\ref{eq:distance})}
\Statex $\mathrm{score}_j$: residual-gradient consistency
  for Gaussian $j$
  \Comment{(\ref{eq:score})}
\Statex $\mathcal{M}_k$: estimated molecular-region mask
  for state $k$
  \Comment{(\ref{eq:support})}
\Statex $e_j$: evidence flag; $c_j$: strike counter
  \Comment{\S\ref{sec:relocation}}
\Statex $p_j^A,p_j^B$: evidence-test $p$-values for subsets $A,B$
\Statex $[P]$: $1$ if $P$ is true, $0$ otherwise
  
\vspace{3mm}
    \State Initialize $\Theta_1,\dots,\Theta_K$ at random
    \State Initialize all strike counters $c_j\gets0$
    \State Mark all masks $\mathcal{M}_k$ as unavailable

    \For{each epoch}
      \For{each particle $i$}
        \State $k^\star \gets \arg\min_k d_{ik}$
          \;($k^\star=1$ if $K=1$)
        \State Render $\hat{y}_{ik^\star}$
          \Comment{(\ref{eq:image_formation})}
        \State Adam step on $\mathcal{L}_i$
          for $\Theta_{k^\star}$ only
          \Comment{(\ref{eq:loss})}

\vspace{3mm}
        \If{densification event in $\mathcal{E}_{\mathrm{d}}$}
          \For{$k=1,\dots,K$}
            \State Draw two disjoint image subsets from state $k$
            \State Compute scores and subset $p$-values \Comment{(\ref{eq:score})}
            \State Split by score, use $\mathcal{M}_k$ if valid \Comment{\S\ref{sec:densification}}
          \EndFor
        \EndIf
        
\vspace{3mm}
        \If{support check in $\mathcal{E}_{\mathrm{s}}$}
          \For{$k=1,\dots,K$}
            \State Estimate $\mathcal{M}_k$
              \Comment{(\ref{eq:support})}
            \If{$\mathcal{M}_k$ is valid}
              \Comment{(\ref{eq:support_valid})}
              \State Draw two probe subsets from state $k$
              \State Compute scores and subset $p$-values \Comment{(\ref{eq:score})}
              \State $e_j \gets [\max(p_j^A,p_j^B)<0.05]$
              \State $c_j \gets (c_j+1)[\mu_j\notin\mathcal{M}_k\land e_j=0]$
              \State Relocate Gaussians with $c_j\ge2$ \Comment{\S\ref{sec:relocation}}
              \State Delete if no destination remains 
            \EndIf
          \EndFor
        \EndIf
      \EndFor

      \State Re-seed unused mixtures (first 25\% of epochs)
        \Comment{\S\ref{sec:assignment}}
    \EndFor

    \State Prune each $\Theta_k$ using its own map
      \Comment{\S\ref{sec:prune}}
    \State \Return $\{\Theta_k\}_{k=1}^{K}$
  \end{algorithmic}
\end{algorithm}
}

\subsection{Gaussian representation}
\label{sec:representation}

Each structural state $k$ is represented by a mixture $\Theta_k$ of anisotropic 3D Gaussians.
Gaussian $j$ is parameterized by its center $\mu_j \in \mathbb{R}^3$, a scale vector $s_j \in \mathbb{R}^3$ with positive entries, a rotation $R_j$ and an amplitude $A_j > 0$. The scale and rotation define the covariance
\begin{equation}
  \Sigma_j = R_j\,\mathrm{diag}(s_j)^2\,R_j^\top .
  \label{eq:covariance}
\end{equation}
As in 3DGS~\cite{kerbl20233d}, this factorization keeps covariance positive definite while keeping optimization unconstrained.
The density of state $k$ is the sum of its normalized Gaussians,
\begin{equation}
  V_k(\mathbf{x}) = \sum_{j \in \Theta_k} A_j\, \mathcal{N}(\mathbf{x};\, \mu_j, \Sigma_j),
  \label{eq:density}
\end{equation}
where $\mathcal{N}$ denotes a normalized 3D Gaussian, so $A_j$ is the integrated density contributed by Gaussian $j$.
Because every Gaussian is an explicit primitive with its own position and extent, its projection has a closed form (\cref{sec:formation}), and the densification and relocation steps (\cref{sec:densification,sec:relocation}) can act on individual Gaussians directly.

\noindent\textbf{Codebook of states.}
CryoSHARP represents the states of a specimen with a \emph{codebook} of $K$ mixtures $\{\Theta_k\}_{k=1}^{K}$, in which each entry, or \emph{code}, is a complete 3D density.
Similar to vector quantization, every particle image is mapped to exactly one code, the one whose projection best matches the image (\cref{sec:assignment}).
Therefore, only that code is updated with the image (\cref{sec:optimization}), and each code is fitted only to its own particles.
The codes share no parameters and each has its own optimizer state, so the number of Gaussians can differ between codes as training proceeds.
By default, $K{=}128$, a fixed capacity larger than the number of states expected in a specimen, and the number of states is never given to the model.
Codes that receive no particles are re-seeded from populated codes during training (\cref{sec:assignment}), so the capacity concentrates on the states present in the data, and one state can be represented by several codes.
When the specimen is known to be homogeneous, $K$ is set to 1, so that every particle belongs to the single code (\cref{sec:ablations}).

\noindent\textbf{Initialization.}
Every code starts from small isotropic Gaussians of equal amplitude, with centers drawn from a normal distribution around the center of the box: $60{,}000$ Gaussians for $K{=}1$ and $4{,}096$ per code for $K{>}1$, drawn independently for each code.

\subsection{Image formation}
\label{sec:formation}

Under the weak-phase approximation, which holds for thin and weakly scattering specimens, a cryo-EM image is a projection of the density along the beam direction, modulated by the microscope's contrast transfer function (CTF).
Explicit Gaussians make this projection exact: the line integral of a 3D Gaussian is a 2D Gaussian, a property widely used by Gaussian-mixture models in cryo-EM~\cite{chen2021deep,chen2026cryosplat}. 
For particle $i$ with rotation $R_i$, Gaussian $j$ projects to a 2D Gaussian with mean and covariance
\begin{equation}
  \mu'_{ij} = \Pi R_i \mu_j, \qquad 
  \Sigma'_{ij} = \Pi R_i \Sigma_j R_i^\top \Pi^\top,
  \label{eq:projection}
\end{equation}
where $\Pi = [\,I_2 \;\; \mathbf{0}\,]$ discards the coordinate along the beam. 
Each amplitude-weighted projected Gaussian has integral $A_j$ for every viewing direction, and the projection of state $k$ is the sum
\begin{equation}
  P_{ik}(\mathbf{u}) = \sum_{j \in \Theta_k} A_j\, \mathcal{N}(\mathbf{u};\, \mu'_{ij}, \Sigma'_{ij}),
  \label{eq:projection_image}
\end{equation}
where $\mathcal{N}$ now denotes the normalized 2D Gaussian.
We evaluate \cref{eq:projection_image} with a tile-based Gaussian rasterizer~\cite{kerbl20233d}. 
Unlike 3DGS for novel-view synthesis, contributions are summed rather than alpha-blended, since a cryo-EM image records transmitted density rather than occluding surfaces. 
The predicted image is obtained in Fourier space, with $\mathcal{F}$ denoting the 2D Fourier transform and $\boldsymbol{\kappa}$ its 2D spatial frequency, by applying the particle's in-plane shift $t_i$ as a phase factor and multiplying by its CTF:
\begin{equation}
    \hat{y}_{ik} = \mathcal{F}^{-1}\!\left\{ \mathrm{CTF}_i \cdot e^{+2\pi \mathrm{i}\, \boldsymbol{\kappa} \cdot t_i} \cdot \mathcal{F}\{P_{ik}\} \right\}
  \label{eq:image_formation}
\end{equation}

\subsection{State assignment}
\label{sec:assignment}

For heterogeneous data, each particle image must first be attributed to one of the $K$ states. 
To avoid rendering every mixture with \cref{eq:image_formation} for each particle, we compare particles and states in Fourier space.
The Fourier slice theorem states that the 2D Fourier transform of a projection is the central slice of the 3D Fourier transform of the density orthogonal to the projection direction. Comparing a particle with a state therefore reduces to extracting a single slice from that state's 3D Fourier transform. 
To make this extraction independent of the number of Gaussians, each mixture is rasterized onto a voxel grid and Fourier-transformed, yielding $\hat{V}_k$. Slices are then obtained by interpolation, and the grids are rebuilt at regular intervals during training so that they follow the evolving mixtures. 
For particle $i$, the CTF-modulated slice of state $k$ is
\begin{equation}
  X_{ik} = \mathrm{CTF}_i \cdot \mathcal{S}_{R_i}\big[\hat{V}_k\big],
  \label{eq:slice}
\end{equation}
where $\mathcal{S}_{R_i}$ extracts the central slice orthogonal to the beam direction of pose $R_i$. 
With $Y_i$ being the 2D Fourier transform of the particle image, the distance between particle $i$ and state $k$ is
\begin{equation}
  d_{ik} = \tfrac{1}{2}\left(1 - \frac{\mathrm{Re}\,\langle Y_i, X_{ik}\rangle}{\|Y_i\|\,\|X_{ik}\|}\right),
  \label{eq:distance}
\end{equation}
evaluated over low spatial frequencies, excluding the zero frequency. 
The cosine form makes the comparison insensitive to overall intensity, and restricting it to low frequencies focuses it on the large-scale differences that separate states while limiting the influence of noise.

Following codebook-based approaches to heterogeneous reconstruction~\cite{gao2026cryokraqen}, each particle is assigned to its nearest state, $k_i^\star = \arg\min_k d_{ik}$. 
The assignment is hard: particle $i$ contributes only to the update of mixture $\Theta_{k_i^\star}$ (\cref{sec:optimization}), so each state is fitted only to its own particles and density specific to one state is not averaged with that of others. 
Since $K$ deliberately exceeds the number of states, some mixtures may receive no particles. 
At the end of each epoch during the first quarter of training, such a mixture is re-seeded as a slightly perturbed copy of a mixture chosen with probability proportional to its number of assigned particles, which redirects unused capacity toward well-populated states.
Re-seeding then stops, so that later re-seeds do not spread states that are already represented over more codes.

In the homogeneous setting ($K{=}1$), all particles are associated with the single mixture, and the framework reduces to standard homogeneous reconstruction without any change to the remaining steps.

\subsection{Optimization}
\label{sec:optimization}

The parameters of the assigned mixture are fitted by minimizing the mean squared error between the observed and the predicted image in real space,
\begin{equation}
  \mathcal{L}_i = \frac{1}{|\Omega|}\,\big\| y_i - \hat{y}_{ik_i^\star} \big\|_2^2 ,
  \label{eq:loss}
\end{equation}
where $\Omega$ denotes the set of image pixels and $\|\cdot\|$ the Euclidean norm.
For homogeneous reconstruction, each step processes a batch of eight particle images, and each projected Gaussian is evaluated only within four standard deviations of its center; for heterogeneous reconstruction, each step processes one image.
Each step updates only the centers, scales, orientations and amplitudes of the assigned mixture $\Theta_{k_i^\star}$.
We use Adam~\cite{kingma2015adam} with a learning rate that decays exponentially over training.

In the homogeneous setting, two further models trained on disjoint halves of the particles provide half-maps for evaluation only (\cref{sec:experiments}).

\subsection{Evidence-guided densification}
\label{sec:densification}

The initial mixtures are too coarse to represent fine structural detail, so additional Gaussians are introduced at densification events: fixed points in training at which the optimization is paused and selected Gaussians are split. 
In the homogeneous setting, two events take place after 0.5 and 1.0 epochs, each adding $30{,}000$ Gaussians. In the heterogeneous setting, two events take place after 10\% and 20\% of training, each adding $2{,}048$ Gaussians per mixture. 
Both events occur early, while the learning rate is still large enough for the new Gaussians to be optimized. 
While the number of Gaussians added at each event is fixed, the evidence score below decides which Gaussians are split.

\noindent\textbf{Evidence score.}
A Gaussian should be split only if the data consistently indicates that the structure it represents is insufficiently resolved. 
We draw a random sample of the mixture’s own training images and divide it into two disjoint halves $h \in \{A, B\}$. 
For image $p$ in this sample and Gaussian $j$, we compute the gradient of the band-limited residual with respect to the Gaussian's center,
\begin{equation}
  g_{pj} = \nabla_{\mu_j} \big\| \mathcal{B}\big(y_p - \hat{y}_p\big) \big\|^2 ,
  \label{eq:grad}
\end{equation}
where $\mathcal{B}$ is a band-pass filter that retains the frequency range in which additional detail is sought (6--4\,\AA{} in the homogeneous and 20--12\,\AA{} in the heterogeneous setting). 
With $S_j^{h} = \sum_{p \in h} g_{pj}$ and $Q_j^{h} = \sum_{p \in h} \|g_{pj}\|^2$, the evidence for Gaussian $j$ is
\begin{equation}
  \mathrm{score}_j = \frac{\big\| S_j^{A} + S_j^{B} \big\|}{\sqrt{Q_j^{A} + Q_j^{B}}} .
  \label{eq:score}
\end{equation}
This self-normalized statistic remains of order one when the per-image gradients are dominated by noise and grows with the number of sampled images when they consistently point in the same direction. 
We also compute the score separately on each half; under isotropic zero-mean gradient noise, its square $\|S_j^h\|^2/Q_j^h$ approximately follows a $\chi^2_3/3$ distribution, which gives the $p$-values $p_j^A$ and $p_j^B$.
For the evidence tests below, a Gaussian must exceed the
significance threshold in both subsets, so that the decision
does not rely on a high score in only one subset.

\noindent\textbf{Selection and splitting.}
At each event, the Gaussians with the highest scores inside the model's support (\cref{sec:relocation}) are selected. 
Gaussians outside the support are selected only if their score is significant in both halves ($p < 0.001$). Before the support is first available, selection is purely by score. 
Each selected Gaussian is replaced by two children, following the splitting rule of~\cite{kerbl20233d}: each child is placed at a point drawn from the parent Gaussian, $\mu_j + R_j(s_j \odot z)$ with an independent $z \sim \mathcal{N}(0, I_3)$, their scales are reduced by a factor of $1.6$, their amplitudes are halved so that the integrated density is preserved, and they inherit the parent's orientation.
Children of Gaussians inside the support are redrawn until they also lie inside it.

\subsection{Support-aware placement and relocation}
\label{sec:relocation}

\begin{figure}[t]
  \vspace{-2mm}
  \centering
  \input{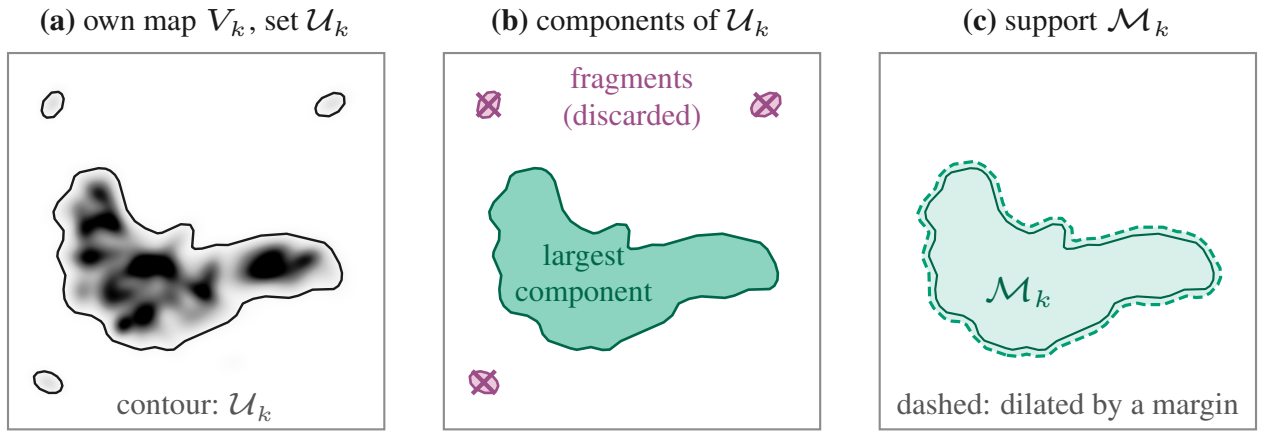}
  \vspace{-6mm}
  \caption{\textbf{Support estimation.} (a)~Above-threshold set $\mathcal{U}_k$ of the mixture's map; (b)~its largest connected component is kept; (c)~the support $\mathcal{M}_k$ is this component dilated by a margin.}
  \label{fig:support}
  \vspace{-4mm}
\end{figure}

Gaussians that drift into the solvent region contribute little to the molecular density and mainly fit noise. 
We therefore track, for each mixture, the region occupied by the molecule and move Gaussians out of the solvent when the data indicates that they are not needed there. 
This region, the \emph{support}, is estimated from the mixture's own map without any reference structure. 
Let $\mathcal{U}_k = \{\mathbf{x} : V_k(\mathbf{x}) \ge \tau_k\}$ denote the set of voxels $\mathbf{x}$ at which the density $V_k$ (\cref{eq:density}) exceeds a threshold $\tau_k$, chosen as the 97th percentile of the voxel values of $V_k$, so that $\mathcal{U}_k$ holds the densest 3\% of the voxels.
The support is then
\begin{equation}
  \mathcal{M}_k = \mathcal{D}_{\delta}\big( \mathcal{C}_{\max}( \mathcal{U}_k ) \big),
  \label{eq:support}
\end{equation}
where $\mathcal{C}_{\max}(\cdot)$ returns the largest connected component of a voxel set, which discards isolated fragments, and $\mathcal{D}_{\delta}(\cdot)$ dilates it by a margin of $\delta{=}2$ voxels so that Gaussians at the boundary of the molecule are not excluded. 
The support is considered valid once the largest component contains nearly all above-threshold voxels,
\begin{equation}
  |\mathcal{C}_{\max}(\mathcal{U}_k)| \ge \rho\, |\mathcal{U}_k| ,
  \label{eq:support_valid}
\end{equation}
\ie, once the density has consolidated into a single connected body ($|\cdot|$ denotes the number of voxels and $\rho{=}0.9$). All decisions dependent on the support are postponed until then.
The same support restricts splitting and child placements in \cref{sec:densification}.

\begin{figure}[t]
  \vspace{-2mm}
  \centering
  \input{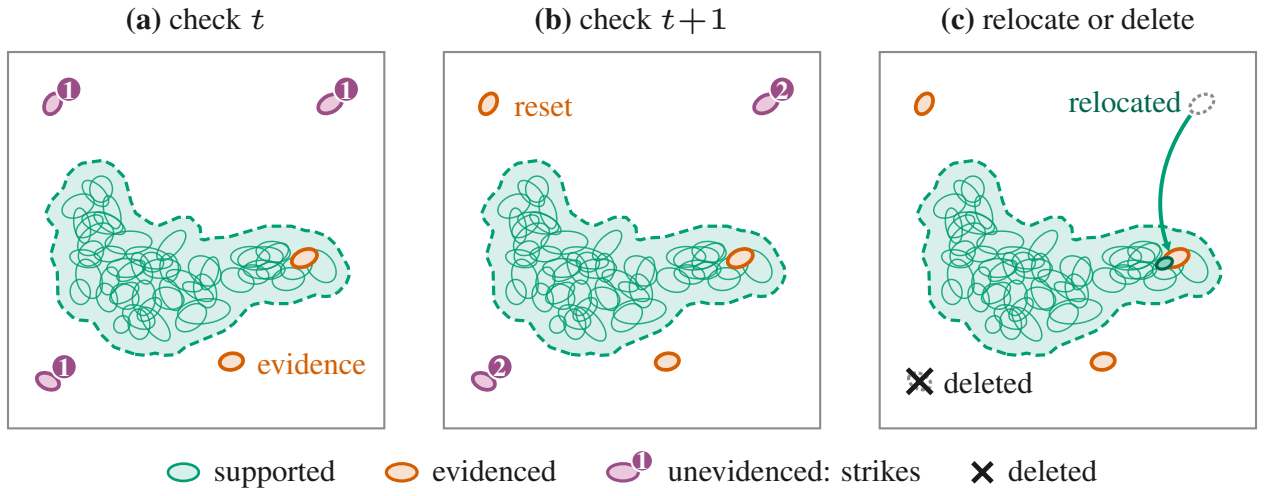} 
  \vspace{-6mm}
  \caption{\textbf{Deferred relocation.} Unevidenced Gaussians outside $\mathcal{M}_k$ receive strikes (a,\,b) and, after two, are relocated next to high-scoring supported Gaussians or deleted (c).}
  \label{fig:relocation}
  \vspace{-4mm}
\end{figure}

The support is re-estimated at regular checks during the early and middle phases of training. 
At each check, a Gaussian outside the support is considered \emph{evidenced} if its score (\cref{eq:score}) is significant in both halves ($p < 0.05$). 
Gaussians outside the support without evidence receive a strike, and the strike count of all other Gaussians is reset. 
After two consecutive strikes, a Gaussian is relocated. 
Relocation proceeds in order of increasing evidence: each such Gaussian is overwritten by a split child of a supported, evidenced Gaussian, with destinations taken in order of decreasing score. 
If no suitable destination remains, the Gaussian is deleted.

The relocation is deferred in two respects: it acts only after the support has stabilized, and only on Gaussians that fail the test at two consecutive checks. 
This prevents the removal of Gaussians that lie temporarily outside the support while the structure is still forming. 
Because unsupported Gaussians are either moved to regions where the data shows unexplained structure or removed altogether, the final number of Gaussians can fall below the growth budget (to 78\% of it on EMPIAR-10180).

\subsection{Solvent pruning}
\label{sec:prune}

Relocation acts only during training and only on Gaussians outside the support, so a trained model may still contain weak Gaussians in the solvent or isolated fragments of density. 
After training, these are removed in a post-processing step that, like the support, relies only on the model's own map and is applied to each mixture independently.

The prune proceeds in two stages. 
In the first stage, the map is low-pass filtered to 15\,\AA{}, and only voxels above a contour level are kept. This level encloses the volume expected from the particle's molecular mass, or lies one standard deviation above the mean when the mass is unknown.
We retain the connected components that contain at least 2\% of the voxels of the largest one and dilate them by a margin, and Gaussians whose centers fall outside them are removed together with Gaussians of negligible amplitude, \ie, below $10^{-3}$ times the median amplitude of the mixture. 
The second stage repeats this analysis on the full-resolution map, where small fragments are no longer merged with the main body by the low-pass filter: Gaussians centered in, or dominating, a small isolated piece are removed unless they are centered in a large piece, and the stage is repeated until no further Gaussians are removed.
The prune serves to clean the final maps rather than to improve their accuracy: it removes at most 7.6\% of the Gaussians of a homogeneous model, and \cref{sec:ablations} measures its effect on accuracy.

\section{Experiments}
\label{sec:experiments}

We evaluate fixed-pose reconstruction across molecular sizes and heterogeneous states, using reference maps and atomic models to assess accuracy.

\begin{table*}[t]
  \vspace{-2mm}
  \centering
  \small
  \setlength{\tabcolsep}{0pt}
  \ifdefined\evaltimewidth\else\newlength{\evaltimewidth}\fi
  \setlength{\evaltimewidth}{0.05\textwidth}
  \setlength{\evalmethodwidth}{0.13\textwidth}
  \setlength{\evaldatasetgap}{6pt}
  \setlength{\evaldatasetwidth}{\dimexpr(\textwidth-\evalmethodwidth-\evaltimewidth-5\evaldatasetgap)/4\relax}
    \caption{\textbf{Homogeneous reconstruction.} Map-to-model FSC at $0.143$ and $0.5$ and $d_{99}$ (\AA, lower is better), and mean training time on one A100 GPU. Best in bold, second best underlined; gray: not ranked. $^\dagger$\,FSC near $0.143$ over several shells; $^\ddagger$\,Nyquist-limited; $^\S$\,estimated.}
  \label{tab:homogeneous}
  \vspace{-3mm}
  \ifdefined\evaltimewidth\else\newlength{\evaltimewidth}\setlength{\evaltimewidth}{0.05\textwidth}\fi
\providecommand{\refrow}[1]{\textcolor{gray}{#1}}
\begin{tabular}{@{}p{\evalmethodwidth}@{\hspace{\evaldatasetgap}}
  >{\centering\arraybackslash}p{\dimexpr\evaldatasetwidth/3\relax}@{}
  >{\centering\arraybackslash}p{\dimexpr\evaldatasetwidth/3\relax}@{}
  >{\centering\arraybackslash}p{\dimexpr\evaldatasetwidth/3\relax}@{\hspace{\evaldatasetgap}}
  >{\centering\arraybackslash}p{\dimexpr\evaldatasetwidth/3\relax}@{}
  >{\centering\arraybackslash}p{\dimexpr\evaldatasetwidth/3\relax}@{}
  >{\centering\arraybackslash}p{\dimexpr\evaldatasetwidth/3\relax}@{\hspace{\evaldatasetgap}}
  >{\centering\arraybackslash}p{\dimexpr\evaldatasetwidth/3\relax}@{}
  >{\centering\arraybackslash}p{\dimexpr\evaldatasetwidth/3\relax}@{}
  >{\centering\arraybackslash}p{\dimexpr\evaldatasetwidth/3\relax}@{\hspace{\evaldatasetgap}}
  >{\centering\arraybackslash}p{\dimexpr\evaldatasetwidth/3\relax}@{}
  >{\centering\arraybackslash}p{\dimexpr\evaldatasetwidth/3\relax}@{}
  >{\centering\arraybackslash}p{\dimexpr\evaldatasetwidth/3\relax}@{\hspace{\evaldatasetgap}}
  >{\centering\arraybackslash}p{\evaltimewidth}@{}}
\toprule
& \multicolumn{3}{c@{\hspace{\evaldatasetgap}}}{EMPIAR-10049}
& \multicolumn{3}{c@{\hspace{\evaldatasetgap}}}{EMPIAR-10076}
& \multicolumn{3}{c@{\hspace{\evaldatasetgap}}}{EMPIAR-10180}
& \multicolumn{3}{c@{\hspace{\evaldatasetgap}}}{EMPIAR-10028}
& Time \\
\cmidrule(lr{\dimexpr\cmidrulekern+\evaldatasetgap\relax}){2-4}\cmidrule(lr{\dimexpr\cmidrulekern+\evaldatasetgap\relax}){5-7}\cmidrule(lr{\dimexpr\cmidrulekern+\evaldatasetgap\relax}){8-10}\cmidrule(lr{\dimexpr\cmidrulekern+\evaldatasetgap\relax}){11-13}
Method & $0.143$ & $0.5$ & $d_{99}$
& $0.143$ & $0.5$ & $d_{99}$
& $0.143$ & $0.5$ & $d_{99}$
& $0.143$ & $0.5$ & $d_{99}$
& (h) \\
\midrule
\refrow{BP reference}
  & \refrow{3.36} & \refrow{4.02} & \refrow{4.23}
  & \refrow{3.43$^\dagger$} & \refrow{6.31} & \refrow{4.51}
  & \refrow{4.34$^\dagger$} & \refrow{9.18} & \refrow{6.79}
  & \refrow{3.71$^\ddagger$} & \refrow{3.77} & \refrow{6.54}
  & \refrow{0.06} \\
\midrule
cryoSPARC
  & 3.73 & \underline{4.18} & \underline{4.64}
  & \textbf{3.43}$^\dagger$ & \textbf{6.25} & \textbf{4.85}
  & \textbf{4.39}$^\dagger$ & \textbf{8.83} & \textbf{6.97}
  & \underline{3.80}$^\ddagger$ & \textbf{3.85} & \textbf{6.12}
  & 0.02 \\
CryoSplat
  & 4.74$^\dagger$ & 6.68 & 6.06
  & 8.44$^\dagger$ & 13.18 & 10.91
  & 14.30 & 22.31 & 20.62
  & 5.67$^\dagger$ & 8.53 & 9.32
  & 1.28$^\S$ \\
CryoSplat (30k)
  & 3.72 & 4.47 & 4.94
  & 5.75$^\dagger$ & 9.46 & 7.92
  & 8.00$^\dagger$ & 14.05 & 10.15
  & 5.70 & 8.41 & 9.37
  & 1.53$^\S$ \\
CryoSplat (120k)
  & \underline{3.30}$^\dagger$ & 4.24 & 4.80
  & 4.99$^\dagger$ & 8.72 & 7.41
  & 6.71$^\dagger$ & 10.84 & 9.10
  & 4.83$^\dagger$ & 7.28 & 8.75
  & 3.62$^\S$ \\
\midrule
\textbf{CryoSHARP}
  & \textbf{2.96}$^\dagger$ & \textbf{3.89} & \textbf{3.54}
  & \underline{3.84}$^\dagger$ & \underline{7.31} & \underline{5.45}
  & \underline{4.55}$^\dagger$ & \underline{9.22} & \underline{7.53}
  & \textbf{3.76}$^{\dagger\ddagger}$ & \underline{5.54} & \underline{7.79}
  & 0.51$^\S$ \\
\bottomrule
\end{tabular}
  \vspace{-1mm}
\end{table*}

\begin{table*}[t]
  \centering
  \small
  \setlength{\tabcolsep}{0pt}
  \ifdefined\evaltimewidth\else\newlength{\evaltimewidth}\fi
  \setlength{\evaltimewidth}{0.05\textwidth}
  \setlength{\evalmethodwidth}{0.19\textwidth}
  \setlength{\evaldatasetgap}{6pt}
  \setlength{\evaldatasetwidth}{\dimexpr(\textwidth-\evalmethodwidth-\evaltimewidth-5\evaldatasetgap)/4\relax}
    \caption{\textbf{Heterogeneous reconstruction.} Masked FSC AUC against the ground truth per image (Img.) and per conformation (Conf.; higher is better), and mean training time on one A100 GPU. Best in bold, second best underlined. $^\S$\,estimated; ${>}$\,lower bound.}
  \label{tab:heterogeneous}
  \vspace{-3mm}
  \ifdefined\evaltimewidth\else\newlength{\evaltimewidth}\setlength{\evaltimewidth}{0.05\textwidth}\fi
\begin{tabular}{@{}p{\evalmethodwidth}@{\hspace{\evaldatasetgap}}
  >{\centering\arraybackslash}p{\dimexpr\evaldatasetwidth/2\relax}@{}
  >{\centering\arraybackslash}p{\dimexpr\evaldatasetwidth/2\relax}@{\hspace{\evaldatasetgap}}
  >{\centering\arraybackslash}p{\dimexpr\evaldatasetwidth/2\relax}@{}
  >{\centering\arraybackslash}p{\dimexpr\evaldatasetwidth/2\relax}@{\hspace{\evaldatasetgap}}
  >{\centering\arraybackslash}p{\dimexpr\evaldatasetwidth/2\relax}@{}
  >{\centering\arraybackslash}p{\dimexpr\evaldatasetwidth/2\relax}@{\hspace{\evaldatasetgap}}
  >{\centering\arraybackslash}p{\dimexpr\evaldatasetwidth/2\relax}@{}
  >{\centering\arraybackslash}p{\dimexpr\evaldatasetwidth/2\relax}@{\hspace{\evaldatasetgap}}
  >{\centering\arraybackslash}p{\evaltimewidth}@{}}
\toprule
& \multicolumn{2}{c@{\hspace{\evaldatasetgap}}}{IgG-1D}
& \multicolumn{2}{c@{\hspace{\evaldatasetgap}}}{IgG-RL}
& \multicolumn{2}{c@{\hspace{\evaldatasetgap}}}{Ribosembly}
& \multicolumn{2}{c@{\hspace{\evaldatasetgap}}}{Tomotwin-100}
& Time \\
\cmidrule(lr{\dimexpr\cmidrulekern+\evaldatasetgap\relax}){2-3}\cmidrule(lr{\dimexpr\cmidrulekern+\evaldatasetgap\relax}){4-5}\cmidrule(lr{\dimexpr\cmidrulekern+\evaldatasetgap\relax}){6-7}\cmidrule(lr{\dimexpr\cmidrulekern+\evaldatasetgap\relax}){8-9}
Method & Img. & Conf. & Img. & Conf. & Img. & Conf. & Img. & Conf. & (h) \\
\midrule
3DVA       & 0.349 & 0.351 & 0.333 & 0.341 & 0.375 & 0.375 & 0.088 & 0.095 & -- \\
RECOVAR    & \textbf{0.386} & \textbf{0.391} & \underline{0.363} & \underline{0.372} & \textbf{0.429} & \textbf{0.430} & 0.258 & 0.306 & ${>}3.3$ \\
cryoDRGN   & 0.351 & 0.366 & 0.331 & 0.349 & 0.412 & \underline{0.415} & 0.316 & \underline{0.321} & 2.09$^\S$ \\
DRGN-AI (fixed poses) & 0.364 & 0.366 & 0.348 & 0.355 & 0.372 & 0.372 & 0.202 & 0.206 & 9.13$^\S$ \\
CryoKRAQEN & 0.375 & -- & 0.352 & -- & 0.418 & -- & 0.335 & -- & -- \\
\midrule
\textbf{CryoSHARP} & \underline{0.382} & \underline{0.385} & \textbf{0.389} & \textbf{0.390} & \underline{0.422} & \underline{0.415} & \textbf{0.380} & \textbf{0.381} & 0.67 \\
\bottomrule
\end{tabular}
  \vspace{-3mm}
\end{table*}

\subsection{Experimental setup}
\label{sec:setup}

\noindent\textbf{Datasets.}
For homogeneous reconstruction, we use four EMPIAR~\cite{iudin2023empiar} datasets whose complexes span a tenfold range in molecular mass, measured in megadaltons (MDa; 1\,MDa is roughly the mass of 9{,}000 amino acids): the RAG1--RAG2 complex (EMPIAR-10049, 0.4\,MDa), \emph{E.~coli} large ribosomal subunit assembly intermediates (EMPIAR-10076, 1.4\,MDa), the pre-catalytic spliceosome (EMPIAR-10180, 2.5\,MDa) and the \emph{P.~falciparum} 80S ribosome (EMPIAR-10028, 4.2\,MDa).
For heterogeneous reconstruction, we use four CryoBench~\cite{jeon2024cryobench} datasets with a ground-truth volume for every state: IgG-1D (one antibody Fab rotating about a dihedral angle, 100 states), IgG-RL (100 conformations of a disordered Fab linker), Ribosembly (16 ribosome assembly states) and Tomotwin-100 (100 different proteins).
All methods use published consensus poses and CTF parameters~\cite{zhong2021cryodrgn,jeon2024cryobench} and keep them fixed.
On the EMPIAR datasets, we hold out 20\% of the particles by micrograph\footnote{By astigmatism group on EMPIAR-10076 (has no micrograph labels).} from training for model selection.

\noindent\textbf{Metrics.}
On the EMPIAR datasets, we measure the map-to-model FSC~\cite{afonine2018new} against the deposited atomic models and report its $0.5$~\cite{rosenthal2003optimal} and $0.143$ crossings.
Because the half-map FSC of Gaussian models stays above $0.143$ up to the Nyquist frequency, reflecting shared poses rather than resolution, we also report $d_{99}$~\cite{afonine2018new}, which is computed from each map alone.
Maps of Gaussian models are computed exactly from the Fourier transform of the mixture.
On CryoBench, we report the area under the masked FSC curve (AUC) against the ground truth~\cite{jeon2024cryobench}, per image (the map assigned to each image) and per conformation (one representative map per state). Both tables also report training time.

\noindent\textbf{Baselines and implementation.}
On the EMPIAR datasets, we compare with CryoSplat~\cite{chen2026cryosplat}, using its released implementation with 2{,}048 Gaussians (32{,}768 on EMPIAR-10028), 30{,}000 Gaussians and 120{,}000 Gaussians, the budget of CryoSHARP, and with homogeneous reconstruction in cryoSPARC~\cite{punjani2017cryosparc} from the same fixed poses. The voxel backprojection (BP) of cryoDRGN~\cite{zhong2021cryodrgn} serves as a reference.
On CryoBench, we compare with the published results of 3DVA~\cite{punjani2021three}, RECOVAR~\cite{gilles2023recovar}, cryoDRGN~\cite{zhong2021cryodrgn}, DRGN-AI~\cite{levy2025cryodrgnai} with fixed poses and CryoKRAQEN~\cite{gao2026cryokraqen}.
For homogeneous reconstruction, CryoSHARP grows from 60{,}000 to at most 120{,}000 Gaussians, while for heterogeneous reconstruction, each code grows from 4{,}096 to at most 8{,}192 Gaussians.
Hyperparameters are identical across datasets within each setting, except that Ribosembly, which contains 3.3 times as many images as the other CryoBench datasets, so we train for 16 instead of 48 epochs.

\subsection{Homogeneous results}
\label{sec:results-hom}

\Cref{tab:homogeneous} compares the maps of all methods with the deposited atomic models.
First, CryoSHARP improves on CryoSplat on every dataset and every measure, including CryoSplat with the same budget of 120{,}000 Gaussians.
At this budget, the improvement grows with the mass of the complex, from $0.35$\,\AA{} at FSC\,$=0.5$ on EMPIAR-10049 to $1.74$\,\AA{} on EMPIAR-10028, so the gain does not come from the number of Gaussians alone. It also trains faster than every CryoSplat configuration, and more than five times faster at the same budget.
Second, against the voxel-based reconstruction of cryoSPARC, the comparison depends on the size of the complex.
On EMPIAR-10049, CryoSHARP is the most accurate method on all three measures, whereas cryoSPARC agrees better with the atomic models of the three larger complexes; we discuss this limitation in \cref{sec:conclusion}.
In turn, a cross-FSC against particle-disjoint reference reconstructions, which requires no atomic model and is reported in the supplementary material, places CryoSHARP first or within one Fourier shell of cryoSPARC on every dataset.
Finally, the cryoDRGN backprojection, shown for reference, follows the same pattern relative to CryoSHARP.

\subsection{Heterogeneous results}
\label{sec:results-het}
\Cref{tab:heterogeneous} reports the accuracy of the reconstructed states.
First, CryoSHARP achieves the highest per-image and per-conformation AUC on IgG-RL and Tomotwin-100 and ranks second to RECOVAR on IgG-1D and Ribosembly.
IgG-RL and Tomotwin-100 each contain 100 states without a low-dimensional structure: IgG-RL samples random conformations of a flexible linker, and Tomotwin-100 consists of 100 unrelated proteins.
Because each state is represented by its own mixture rather than decoded from a shared model, CryoSHARP does not need to fit such states into a common parameterization, and its advantage is largest on Tomotwin-100, where it exceeds the best baseline by $0.045$ per image and $0.060$ per conformation.
Second, Ribosembly contains only 16 states, far fewer than the 128 codes, so several states are split across codes and each code is fitted to only part of a state's images; CryoSHARP nevertheless ranks second per image and level with cryoDRGN per conformation.
Finally, the per-state maps of CryoSHARP are sharper than those of cryoDRGN on all four datasets, with a lower $d_{99}$ reported in the supplementary material.

\begin{table*}[t]
  \vspace{-2mm}
  \centering
  \small
  \caption{\textbf{Components of CryoSHARP.} Map-to-model FSC at $0.5$ and $d_{99}$ (homogeneous) and per-image AUC (heterogeneous). Top: densification variants without support, relocation or solvent prune (one seed). Bottom: CryoSHARP and variants that remove one component (mean of two seeds).}
  \label{tab:ablation}
  \vspace{-2mm}
  \setlength{\tabcolsep}{4.5pt}
  \begin{tabular}{@{}lccc@{\hspace{1em}}ccc@{\hspace{1em}}cccc@{}}
    \toprule
    & \multicolumn{3}{c}{Homogeneous: FSC $0.5$ (\AA)\,$\downarrow$} & \multicolumn{3}{c}{Homogeneous: $d_{99}$ (\AA)\,$\downarrow$} & \multicolumn{4}{c}{Heterogeneous: per-image AUC\,$\uparrow$} \\
    \cmidrule(r{1em}){2-4}\cmidrule(r{1em}){5-7}\cmidrule(l){8-11}
    & 10049 & 10076 & 10180 & 10049 & 10076 & 10180 & IgG-1D & IgG-RL & Ribosembly & Tomotwin-100 \\
    \midrule
    No densification          & 4.96 & 9.52 & 9.65 & 6.03 & 8.76 & 8.70 & 0.3692 & 0.3671 & 0.3785 & 0.3832 \\
    Random split selection    & 3.98 & 7.74 & 9.33 & 4.53 & 7.16 & 8.32 & 0.3714 & 0.3741 & 0.3971 & 0.3785 \\
    Gradient split selection  & 3.98 & 7.71 & 9.18 & 4.26 & 5.97 & 7.52 & 0.3802 & 0.3849 & 0.4198 & 0.3773 \\
    \midrule
    CryoSHARP (full)          & 3.89 & 7.31 & 9.22 & 3.54 & 5.45 & 7.53 & 0.3818 & 0.3892 & 0.4224 & 0.3803 \\
    \midrule
    No support or relocation  & 3.86 & 7.72 & 9.30 & 4.12 & 6.28 & 8.08 & 0.3784 & 0.3876 & 0.4114 & 0.3793 \\
    No solvent prune          & 3.89 & 7.30 & 9.21 & 3.54 & 5.45 & 7.55 & 0.3800 & 0.3874 & 0.4221 & 0.3793 \\
    \bottomrule
  \end{tabular}
  \vspace{-2mm}
\end{table*}

\begin{table}[t]
  \centering
  \small
  \setlength{\tabcolsep}{3.5pt}
    \caption{\textbf{Codebook on homogeneous data.} Codes holding at least 1\% of the images, share of the most populated code, and its map-to-model FSC ($K{=}8$: two seeds; $K{=}128$: one seed).}
  \label{tab:k}
  \vspace{-1mm}
  \begin{tabular}{@{}llccc@{}}
    \toprule
    & & Codes with & Top & FSC $0.5$ of top \\
    Dataset & $K$ & ${\ge}1\%$ of images & code & code (\AA)\,$\downarrow$ \\
    \midrule
    \multirow{3}{*}{EMPIAR-10049} & 1   & 1  & 100\%  & 3.89 \\
                 & 8   & 1  & 99.5\% & 4.13 \\
                 & 128 & 39 & 4\%    & 5.47 \\
    \midrule
    \multirow{2}{*}{EMPIAR-10076} & 1   & 1  & 100\%  & 7.31 \\
                 & 128 & 4  & 49\%   & 7.07 \\
    \midrule
    \multirow{2}{*}{EMPIAR-10180} & 1   & 1  & 100\%  & 9.22 \\
                 & 128 & 7  & 19\%   & 11.87 \\
    \bottomrule
  \end{tabular}
  \vspace{-4mm}
\end{table}

\subsection{Ablation studies}
\label{sec:ablations}

We assess the contributions of Gaussian allocation and codebook capacity in \cref{tab:ablation,tab:k}.

\noindent\textbf{Gaussian allocation.}
The full CryoSHARP pipeline outperforms simpler variants with no densification, random splitting, or gradient-based splitting (\cref{tab:ablation} top) on most datasets.
These baselines omit support, relocation, and solvent pruning, so the comparison assesses the complete allocation strategy.
On the bottom of \cref{tab:ablation} we show component removal to clarify the role of support management: removing support and relocation raises $d_{99}$ on every homogeneous dataset and lowers AUC on every heterogeneous dataset.
The final solvent prune removes residual solvent Gaussians with little effect on reconstruction metrics.

\noindent\textbf{Codebook capacity.}
The oversized default codebook can divide homogeneous data across several codes, partly by viewing direction, reducing the images available to each mixture.
On EMPIAR-10049 and 10180, the most populated code is less accurate than single-code reconstruction, supporting the use of $K{=}1$ for known homogeneous specimens.
EMPIAR-10076 is an exception: it contains assembly intermediates, and its most populated code achieves better map-to-model FSC than the single-code reconstruction.
\section{Conclusion}
\label{sec:conclusion}
We presented CryoSHARP, a unified framework for homogeneous and heterogeneous cryo-EM reconstruction. By combining hard particle assignments with independent Gaussian mixtures, it fits each density only to its assigned particles. Within these mixtures, residual-gradient consistency guides scheduled splitting, while support-aware relocation and pruning concentrate primitives on molecular density. 
The full framework outperforms simple densification baselines on most datasets, improves reconstruction over CryoSplat and achieves the highest evaluated AUCs on IgG-RL and Tomotwin-100.
The results on Tomotwin-100 demonstrate that the same reconstruction procedure can accommodate unrelated proteins as well as conformational variation. Independent mixtures provide the flexibility to fit these distinct structures without requiring a shared parameterization of their densities.

\noindent\textbf{Limitations.}
CryoSHARP keeps consensus poses and CTF parameters fixed, so errors in these estimates propagate into reconstruction. Its common Gaussian budget may also limit fine detail on larger complexes, where cryoSPARC reaches better map-to-model FSC resolutions at the $0.5$ threshold. The discrete codebook introduces a further limitation: continuous motion is approximated by snapshots, and an oversized codebook can distribute one biological state across several codes. Each mixture then receives only part of that state's images, and codes can also specialize by viewing direction. Merging similar codes after training does not recover the state count. For known homogeneous specimens, we therefore use $K=1$.

\noindent\textbf{Future work.}
These limitations motivate joint pose refinement to reduce errors inherited from consensus estimates and evidence-controlled Gaussian budgets that adapt capacity to each mixture. Automatic codebook sizing could balance the separation of distinct structures against the particle evidence available to reconstruct each density, reducing unnecessary fragmentation. Modeling motion continuously between related codes could then extend the representation beyond discrete snapshots.
\section*{LLM Usage Statement}
We used LLM-based tools in both the research and the writing of this paper.
For the research, coding agents based on Claude (Anthropic), run in Claude Code, implemented and debugged parts of the training and evaluation code under the authors' direction, ran and monitored experiments, and collected the logged results into tables.
For the writing, Claude helped draft and edit the text, wrote the code that generates the figures and the table layouts, and checked the text against the tables; Gemini (Google) gave feedback on a draft.
The authors reviewed all LLM-generated text, code and figures, checked the reported numbers against the experiment logs, and take full responsibility for the content of this paper.

\section*{Acknowledgements}
For computer time, this research used the resources of the Supercomputing Laboratory at King Abdullah University of Science \& Technology (KAUST) in Thuwal, Saudi Arabia.
{
    \small
    \bibliographystyle{ieeenat_fullname}
    \bibliography{main}

\begin{thebibliography}{21}
\providecommand{\natexlab}[1]{#1}
\providecommand{\url}[1]{\texttt{#1}}
\expandafter\ifx\csname urlstyle\endcsname\relax
  \providecommand{\doi}[1]{doi: #1}\else
  \providecommand{\doi}{doi: \begingroup \urlstyle{rm}\Url}\fi

\bibitem[Afonine et~al.(2018)Afonine, Klaholz, Moriarty, Poon, Sobolev,
  Terwilliger, Adams, and Urzhumtsev]{afonine2018new}
Pavel~V. Afonine, Bruno~P. Klaholz, Nigel~W. Moriarty, Billy~K. Poon, Oleg~V.
  Sobolev, Thomas~C. Terwilliger, Paul~D. Adams, and Alexandre Urzhumtsev.
\newblock New tools for the analysis and validation of cryo-{EM} maps and
  atomic models.
\newblock \emph{Acta Crystallographica Section D}, 74\penalty0 (9):\penalty0
  814--840, 2018.

\bibitem[Chen and Ludtke(2021)]{chen2021deep}
Muyuan Chen and Steven~J. Ludtke.
\newblock Deep learning-based mixed-dimensional {G}aussian mixture model for
  characterizing variability in cryo-{EM}.
\newblock \emph{Nature Methods}, 18\penalty0 (8):\penalty0 930--936, 2021.

\bibitem[Chen and Ling(2026)]{chen2026cryosplat}
Suyi Chen and Haibin Ling.
\newblock {CryoSplat}: {G}aussian splatting for cryo-{EM} homogeneous
  reconstruction.
\newblock In \emph{ICLR}, 2026.

\bibitem[Gao et~al.(2026)Gao, Wu, and He]{gao2026cryokraqen}
Wenyuan Gao, Yutan Wu, and Xuming He.
\newblock {CryoKRAQEN}: Kernel-regularized annealing for quantized embedding
  networks in cryo-{EM} heterogeneous reconstruction.
\newblock In \emph{CVPR}, 2026.

\bibitem[Gilles and Singer(2023)]{gilles2023recovar}
Marc~Aur{\`e}le Gilles and Amit Singer.
\newblock Cryo-{EM} heterogeneity analysis using regularized covariance
  estimation and kernel regression.
\newblock \emph{bioRxiv}, 2023.
\newblock doi:10.1101/2023.10.28.564422.

\bibitem[Gu et~al.(2026)Gu, Jeon, Ma, Yeung-Levy, and Zhong]{gu2026cryohype}
Jeffrey Gu, Minkyu Jeon, Ambri Ma, Serena Yeung-Levy, and Ellen~D. Zhong.
\newblock {CryoHype}: Reconstructing a thousand cryo-{EM} structures with
  transformer-based hypernetworks.
\newblock In \emph{CVPR}, 2026.

\bibitem[Iudin et~al.(2023)Iudin, Korir, Somasundharam, Weyand, Cattavitello,
  Fonseca, Salih, Kleywegt, and Patwardhan]{iudin2023empiar}
Andrii Iudin, Paul~K. Korir, Sriram Somasundharam, Simone Weyand, Cesare
  Cattavitello, Neli Fonseca, Osman Salih, Gerard~J. Kleywegt, and Ardan
  Patwardhan.
\newblock {EMPIAR}: the {E}lectron {M}icroscopy {P}ublic {I}mage {A}rchive.
\newblock \emph{Nucleic Acids Research}, 51\penalty0 (D1):\penalty0
  D1503--D1511, 2023.

\bibitem[Jeon et~al.(2024)Jeon, Raghu, Astore, Woollard, Feathers, Kaz, Hanson,
  Cossio, and Zhong]{jeon2024cryobench}
Minkyu Jeon, Rishwanth Raghu, Miro~A. Astore, Geoffrey Woollard, J.~Ryan
  Feathers, Alkin Kaz, Sonya~M. Hanson, Pilar Cossio, and Ellen~D. Zhong.
\newblock {CryoBench}: Diverse and challenging datasets for the heterogeneity
  problem in cryo-{EM}.
\newblock In \emph{NeurIPS Datasets and Benchmarks Track}, 2024.

\bibitem[Kerbl et~al.(2023)Kerbl, Kopanas, Leimk{\"u}hler, and
  Drettakis]{kerbl20233d}
Bernhard Kerbl, Georgios Kopanas, Thomas Leimk{\"u}hler, and George Drettakis.
\newblock {3D} {G}aussian splatting for real-time radiance field rendering.
\newblock \emph{ACM TOG}, 42\penalty0 (4):\penalty0 139:1--139:14, 2023.

\bibitem[Kingma and Ba(2015)]{kingma2015adam}
Diederik~P. Kingma and Jimmy Ba.
\newblock Adam: A method for stochastic optimization.
\newblock In \emph{ICLR}, 2015.

\bibitem[Levy et~al.(2025)Levy, Raghu, Feathers, Grzadkowski, Poitevin,
  Johnston, Vallese, Clarke, Wetzstein, and Zhong]{levy2025cryodrgnai}
Axel Levy, Rishwanth Raghu, J.~Ryan Feathers, Michal Grzadkowski,
  Fr{\'e}d{\'e}ric Poitevin, Jake~D. Johnston, Francesca Vallese, Oliver~Biggs
  Clarke, Gordon Wetzstein, and Ellen~D. Zhong.
\newblock {CryoDRGN-AI}: neural ab initio reconstruction of challenging
  cryo-{EM} and cryo-{ET} datasets.
\newblock \emph{Nature Methods}, 2025.

\bibitem[Li et~al.(2024)Li, Zhou, Yuan, Ye, and Gu]{li2024cryostar}
Yilai Li, Yi Zhou, Jing Yuan, Fei Ye, and Quanquan Gu.
\newblock {CryoSTAR}: leveraging structural priors and constraints for
  cryo-{EM} heterogeneous reconstruction.
\newblock \emph{Nature Methods}, 2024.

\bibitem[Punjani and Fleet(2021)]{punjani2021three}
Ali Punjani and David~J. Fleet.
\newblock {3D} variability analysis: Resolving continuous flexibility and
  discrete heterogeneity from single particle cryo-{EM}.
\newblock \emph{Journal of Structural Biology}, 213\penalty0 (2):\penalty0
  107702, 2021.

\bibitem[Punjani and Fleet(2023)]{punjani2023flex}
Ali Punjani and David~J. Fleet.
\newblock {3DFlex}: determining structure and motion of flexible proteins from
  cryo-{EM}.
\newblock \emph{Nature Methods}, 20\penalty0 (6):\penalty0 860--870, 2023.

\bibitem[Punjani et~al.(2017)Punjani, Rubinstein, Fleet, and
  Brubaker]{punjani2017cryosparc}
Ali Punjani, John~L. Rubinstein, David~J. Fleet, and Marcus~A. Brubaker.
\newblock {cryoSPARC}: algorithms for rapid unsupervised cryo-{EM} structure
  determination.
\newblock \emph{Nature Methods}, 14\penalty0 (3):\penalty0 290--296, 2017.

\bibitem[Qu et~al.(2025)Qu, Wang, Zhang, Peng, and Chen]{qu2025gem}
Huaizhi Qu, Xiao Wang, Gengwei Zhang, Jie Peng, and Tianlong Chen.
\newblock {GEM}: {3D} {Gaussian} splatting for efficient and accurate cryo-{EM}
  reconstruction.
\newblock \emph{arXiv preprint arXiv:2509.25075}, 2025.

\bibitem[Rosenthal and Henderson(2003)]{rosenthal2003optimal}
Peter~B. Rosenthal and Richard Henderson.
\newblock Optimal determination of particle orientation, absolute hand, and
  contrast loss in single-particle electron cryomicroscopy.
\newblock \emph{Journal of Molecular Biology}, 333\penalty0 (4):\penalty0
  721--745, 2003.

\bibitem[Scheres(2012)]{scheres2012relion}
Sjors H.~W. Scheres.
\newblock {RELION}: Implementation of a {B}ayesian approach to cryo-{EM}
  structure determination.
\newblock \emph{Journal of Structural Biology}, 180\penalty0 (3):\penalty0
  519--530, 2012.

\bibitem[Shekarforoush et~al.(2025)Shekarforoush, Lindell, Brubaker, and
  Fleet]{shekarforoush2025cryospire}
Shayan Shekarforoush, David~B. Lindell, Marcus~A. Brubaker, and David~J. Fleet.
\newblock Reconstructing heterogeneous biomolecules via hierarchical {G}aussian
  mixtures and part discovery.
\newblock \emph{arXiv preprint arXiv:2506.09063}, 2025.

\bibitem[Zhong et~al.(2021{\natexlab{a}})Zhong, Bepler, Berger, and
  Davis]{zhong2021cryodrgn}
Ellen~D. Zhong, Tristan Bepler, Bonnie Berger, and Joseph~H. Davis.
\newblock {CryoDRGN}: reconstruction of heterogeneous cryo-{EM} structures
  using neural networks.
\newblock \emph{Nature Methods}, 18\penalty0 (2):\penalty0 176--185,
  2021{\natexlab{a}}.

\bibitem[Zhong et~al.(2021{\natexlab{b}})Zhong, Lerer, Davis, and
  Berger]{zhong2021cryodrgn2}
Ellen~D. Zhong, Adam Lerer, Joseph~H. Davis, and Bonnie Berger.
\newblock {CryoDRGN2}: Ab initio neural reconstruction of {3D} protein
  structures from real cryo-{EM} images.
\newblock In \emph{ICCV}, 2021{\natexlab{b}}.

\end{thebibliography}
}

\clearpage
\maketitlesupplementary
\appendix          %
\section{Experimental details}
\label{sec:supp-details}

\paragraph{Training particles.}
On the EMPIAR datasets, 20\% of the particles are held out by micrograph (by astigmatism group on EMPIAR-10076, which has no micrograph labels) and used only for model selection.
On EMPIAR-10049, a further 9.9\% of the particles form a test set that is never used.
CryoSHARP, cryoSPARC and the backprojection reference train on the same particles, whereas CryoSplat uses all particles (\cref{tab:supp-split}).
CryoSplat runs its released implementation with the published settings, apart from the number of Gaussians in the 30k and 120k variants and 4 instead of 5 epochs in its default run on EMPIAR-10028.
For speed, its build uses batched, tiled rasterization and CUDA-graph capture, which changes only the order of floating-point summation.

\begin{table}[h]
\vspace{-2mm}
  \centering
  \footnotesize
  \setlength{\tabcolsep}{3pt}
  \caption{\textbf{Training particles} on the EMPIAR datasets.}
  \label{tab:supp-split}
  \vspace{-3mm}
  \begin{tabular}{@{}lcccc@{}}
    \toprule
    Method & 10049 & 10076 & 10180 & 10028 \\
    \midrule
    CryoSHARP, cryoSPARC, BP & 75{,}746 & 105{,}480 & 261{,}822 & 84{,}068 \\
                             & (69.8\%) & (80.0\%) & (80.0\%) & (79.9\%) \\
    CryoSplat                & 108{,}544 & 131{,}899 & 327{,}419 & 105{,}247 \\
    \bottomrule
  \end{tabular}
  \vspace{-3mm}
\end{table}

\paragraph{Training time.}
Every timed method runs on one NVIDIA A100 (80\,GB) with seed 42 in dedicated timing runs (\cref{tab:supp-times}).
Runs longer than 45 minutes are timed over at least three epochs after the model stops growing and extrapolated as setup time plus time per epoch times the number of epochs ($^\S$).
The cryoSPARC times are those of the original reconstruction jobs (given poses) on the same GPU type.
CryoSplat is timed with its full and half-map models trained in one process, and its reported metrics come from the original runs.
RECOVAR did not finish on Ribosembly, where it was memory-bound at 90\,GB, or on Tomotwin-100 within 5.9\,h, so these entries and its mean are lower bounds.
3DVA and CryoKRAQEN are not timed: their scores are taken from the literature, and the code of CryoKRAQEN is not available.

\begin{table}[h]
\vspace{-2mm}
  \centering
  \footnotesize
  \setlength{\tabcolsep}{3.5pt}
  \caption{\textbf{Training time} (h) on one A100 GPU. Best in bold, second best underlined, reference in gray. $^\S$\,Extrapolated. ${>}$\,Lower bound.}
  \label{tab:supp-times}
  \vspace{-3mm}
  \begin{tabular}{@{}lccccc@{}}
    \toprule
    Method & 10049 & 10076 & 10180 & 10028 & Mean \\
    \midrule
    \textcolor{gray}{BP reference} & \textcolor{gray}{0.03} & \textcolor{gray}{0.06} & \textcolor{gray}{0.09} & \textcolor{gray}{0.05} & \textcolor{gray}{0.06} \\
    cryoSPARC         & \textbf{0.01} & \textbf{0.02} & \textbf{0.04} & \textbf{0.02} & \textbf{0.02} \\
    CryoSplat         & 0.76 & 0.92$^\S$ & 2.49$^\S$ & 0.97$^\S$ & 1.28$^\S$ \\
    CryoSplat (30k)   & 0.82$^\S$ & 1.24$^\S$ & 3.15$^\S$ & 0.92$^\S$ & 1.53$^\S$ \\
    CryoSplat (120k)  & 1.64$^\S$ & 2.97$^\S$ & 7.73$^\S$ & 2.14$^\S$ & 3.62$^\S$ \\
    \midrule
    CryoSHARP         & \underline{0.22} & \underline{0.44} & \underline{0.99}$^\S$ & \underline{0.38} & \underline{0.51}$^\S$ \\
    \midrule
    Method & IgG-1D & IgG-RL & Ribo. & Tomo. & Mean \\
    \midrule
    RECOVAR           & \textbf{0.48} & \underline{0.99} & ${>}5.9$ & ${>}5.9$ & ${>}3.3$ \\
    cryoDRGN          & 1.30$^\S$ & 1.32$^\S$ & \underline{4.43}$^\S$ & \underline{1.31}$^\S$ & \underline{2.09}$^\S$ \\
    DRGN-AI (fixed)   & 5.89$^\S$ & 6.00$^\S$ & 18.65$^\S$ & 5.97$^\S$ & 9.13$^\S$ \\
    \midrule
    CryoSHARP         & \underline{0.66} & \textbf{0.68} & \textbf{0.73} & \textbf{0.62} & \textbf{0.67} \\
    \bottomrule
  \end{tabular}
  \vspace{-3mm}
\end{table}

\paragraph{Evidence tests.}
The tests of \cref{sec:densification,sec:relocation} compare the per-half statistic $\|S_j^h\|/\sqrt{Q_j^h}$ with $\sqrt{q_{1-\alpha}/3}$, where $q_{1-\alpha}$ is the $(1-\alpha)$ quantile of the $\chi^2_3$ distribution, which is equivalent to $p_j^h<\alpha$.
Inside the support, densification splits the Gaussians with the highest pooled score (\cref{eq:score}) without a test.
A Gaussian outside the support is split only if both halves reach $2.329$ ($\alpha=0.001$) and its pooled score is at least that of the weakest Gaussian selected inside the support.
For relocation, a Gaussian is evidenced if both halves reach $1.614$ ($\alpha=0.05$).
At $K{>}1$, the tests run per code on the images assigned to it. Any codes with too few images skip the test at that event.

\paragraph{Rendering of \cref{fig:hero}.}
For display, the overview maps are low-pass filtered with a Gaussian filter whose transfer is $0.5$ at $3.89$\,\AA{} (EMPIAR-10049) or $7$\,\AA{} (IgG-1D), and contoured at the level that encloses the same volume as the unfiltered map at its molecular-mass level.
The zoom shows the unfiltered map within $2.5$\,\AA{} of the atomic model of the helix (chain C, residues 496--510 of PDB 3JBX).
The four IgG-1D states (0, 25, 50 and 75) are $90^\circ$ apart along the rotation of the Fab arm. Each shows the map of the code that represents the state, and the two middle states are turned a further $25^\circ$ for visibility.

\section{Maps of Gaussian models}
\label{sec:supp-readout}

Every metric is computed on voxel maps, so each Gaussian mixture is first converted into a map.
All comparisons with other methods use the \emph{Fourier-exact} map: the closed-form Fourier transform of the mixture,
$\hat{V}_k(\boldsymbol{\xi}) = \sum_{j} A_j \exp(-2\pi^2 \boldsymbol{\xi}^\top \Sigma_j \boldsymbol{\xi}) \exp(-2\pi \mathrm{i}\, \boldsymbol{\xi}\cdot\mu_j)$, with $\boldsymbol{\xi}$ the 3D spatial frequency,
is evaluated on the frequency grid of the box up to the Nyquist frequency and converted to a map by an inverse discrete Fourier transform.
Where the total mass of the voxelized and Fourier-exact maps differs by more than 1\%, because mass lies outside the box or Gaussians are much narrower than a voxel, the transform is evaluated on a box zero-padded to twice the size and cropped back.
The alternative, a \emph{voxelized} map, evaluates the mixture (\cref{eq:density}) at the voxel centers, as the training renderer does at pixel centers.
The two maps agree for Gaussians wider than a voxel and differ for narrower ones, whose voxelized values depend on where the voxel centers fall (\cref{sec:supp-het}).

\section{Homogeneous reconstruction without an atomic model}
\label{sec:supp-xfsc}

Gold-standard half-map FSC assumes that the two half-maps are reconstructed independently, including their particle poses.
This does not hold here: all methods use the fixed poses of one consensus refinement over all particles, so both halves inherit the same alignment.
Since a Gaussian model also renders a noise-free map, its two half-models agree even at frequencies that carry no signal, and their FSC stays above $0.143$ up to the Nyquist frequency.
We therefore compare each method's half-map reconstructions with plain backprojections of the opposite half of the training particles, computed by cryoDRGN (\cref{tab:supp-xfsc}).
Each backprojection keeps the noise of particles that the compared model never saw, so noise-free agreement no longer inflates the FSC.
The poses remain shared, but they are the same for every method.

\begin{table}[h]
\vspace{-2mm}
  \centering
  \footnotesize
  \setlength{\tabcolsep}{4pt}
  \caption{\textbf{Cross-FSC against particle-disjoint references.} Resolution at FSC $0.143$ (\AA, lower is better). Nyq.: above $0.143$ up to the Nyquist frequency ($2.46$, $3.28$, $4.25$ and $3.77$\,\AA). Best in bold, second best underlined.}
  \label{tab:supp-xfsc}
  \vspace{-3mm}
  \begin{tabular}{@{}lcccc@{}}
    \toprule
    \emph{Unmasked} & 10049 & 10076 & 10180 & 10028 \\
    \midrule
    cryoSPARC        & 4.29 & \underline{4.51} & \underline{5.73} & \underline{3.92} \\
    CryoSplat        & 4.72 & 6.35 & 8.77 & 5.81 \\
    CryoSplat (30k)  & \underline{4.07} & 4.93 & 6.48 & 5.88 \\
    CryoSplat (120k) & \underline{4.07} & 4.82 & 5.91 & 5.42 \\
    \midrule
    CryoSHARP        & \textbf{3.81} & \textbf{3.85} & \textbf{4.48} & \textbf{3.91} \\
    \midrule
    \emph{Masked} & 10049 & 10076 & 10180 & 10028 \\
    \midrule
    cryoSPARC        & \underline{3.75} & \textbf{3.44} & \underline{4.28} & \textbf{Nyq.} \\
    CryoSplat        & 4.63 & 5.99 & 8.77 & 5.68 \\
    CryoSplat (30k)  & 3.87 & 4.61 & 5.85 & 5.74 \\
    CryoSplat (120k) & \underline{3.75} & 4.51 & 5.44 & 5.36 \\
    \midrule
    CryoSHARP        & \textbf{3.58} & \underline{3.45} & \textbf{Nyq.} & \textbf{Nyq.} \\
    \bottomrule
  \end{tabular}
  \vspace{-3mm}
\end{table}

Without an atomic model, CryoSHARP is first or within one Fourier shell of cryoSPARC on every dataset.
It is behind only on the masked EMPIAR-10076 maps, by one shell ($3.45$ vs.\ $3.44$\,\AA), and on EMPIAR-10028 both stay above $0.143$ up to the Nyquist frequency when masked.
CryoSplat does not export the Gaussians of its half-map models, only their voxelized maps, so its cross-FSC uses these maps.

\section{Heterogeneous reconstruction: per-state $d_{99}$}
\label{sec:supp-het}

\Cref{tab:supp-het-readout} gives the masked $d_{99}$ of the per-state maps and compares the Fourier-exact maps used in \cref{tab:heterogeneous} with voxelized maps of the same models.
With either kind of map, the per-state maps of CryoSHARP have a lower $d_{99}$ than those of cryoDRGN on all four datasets.
Between the two kinds of map, the AUC changes by only $0.001$--$0.008$, whereas the voxelized maps reach a $0.6$--$1.2$\,\AA{} lower $d_{99}$.
Voxelizing the seed-42 models on grids two and four times finer and Fourier-cropping them to the box closes this gap: $d_{99}$ comes within $0.005$ and $0.002$\,\AA{} of the Fourier-exact values.
The lower $d_{99}$ of voxelized maps therefore comes from sampling Gaussians narrower than a voxel on a coarse grid rather than from structure in the model.

\begin{table}[h]
\vspace{-2mm}
  \centering
  \footnotesize
  \setlength{\tabcolsep}{4pt}
  \caption{\textbf{Per-state $d_{99}$ of the heterogeneous models} (masked, mean over states). FX, Vox.: CryoSHARP with Fourier-exact and voxelized maps (mean of two seeds). cryoDRGN: retrained by us. GT: ground truth. Bold: better of FX and cryoDRGN.}
  \label{tab:supp-het-readout}
  \vspace{-3mm}
  \begin{tabular}{@{}lcccc@{}}
    \toprule
    \emph{AUC}\,$\uparrow$ & \multicolumn{2}{c}{Per-image} & \multicolumn{2}{c}{Per-conformation} \\
    \cmidrule(lr){2-3}\cmidrule(l){4-5}
    Dataset & FX & Vox. & FX & Vox. \\
    \midrule
    IgG-1D       & 0.3818 & 0.3795 & 0.3853 & 0.3831 \\
    IgG-RL       & 0.3892 & 0.3861 & 0.3897 & 0.3866 \\
    Ribosembly   & 0.4224 & 0.4216 & 0.4147 & 0.4130 \\
    Tomotwin-100 & 0.3803 & 0.3726 & 0.3808 & 0.3731 \\
    \midrule
    \emph{$d_{99}$} (\AA)\,$\downarrow$ & FX & Vox. & cryoDRGN & \textcolor{gray}{GT} \\
    \midrule
    IgG-1D       & \textbf{6.90} & 6.08 & 7.18  & \textcolor{gray}{4.26} \\
    IgG-RL       & \textbf{7.06} & 6.18 & 7.29  & \textcolor{gray}{4.33} \\
    Ribosembly   & \textbf{6.98} & 6.42 & 7.46  & \textcolor{gray}{4.43} \\
    Tomotwin-100 & \textbf{8.62} & 7.45 & 14.24 & \textcolor{gray}{6.52} \\
    \bottomrule
  \end{tabular}
  \vspace{-3mm}
\end{table}

\section{Additional ablations}
\label{sec:supp-ablations}

\subsection{Gaussian count and solvent prune}
\label{sec:supp-abl-count}

Relocation deletes Gaussians that stay outside the support without evidence when no destination remains, so the final count can fall below the budget (\cref{tab:supp-count}).
The prune then removes at most 7.6\% of the Gaussians at $K{=}1$ and changes the map-to-model FSC and $d_{99}$ by at most $0.02$\,\AA{} (\cref{tab:ablation}).

\begin{table}[h]
\vspace{-2mm}
  \centering
  \footnotesize
  \setlength{\tabcolsep}{4pt}
  \caption{\textbf{Gaussian count at $K{=}1$} (budget $120{,}000$): Gaussians at the end of training and removed by the solvent prune.}
  \label{tab:supp-count}
  \vspace{-3mm}
  \begin{tabular}{@{}lcc@{}}
    \toprule
    Dataset & End of training & Removed by prune \\
    \midrule
    10049 & 119{,}131 & 116 (0.10\%) \\
    10076 & 116{,}564 & 2{,}142 (1.84\%) \\
    10180 & 93{,}597 & 7{,}072 (7.56\%) \\
    10028 & 120{,}000 & ${<}1$ (${<}0.001$\%) \\
    \bottomrule
  \end{tabular}
  \vspace{-3mm}
\end{table}

\subsection{Codebook on homogeneous data}
\label{sec:supp-abl-codebook}

With $K{=}128$ (\cref{tab:k}), the most populated codes are biased toward particular viewing directions: their Jensen--Shannon divergence from the viewing directions of all images ($0.124$, $0.0084$ and $0.031$ on EMPIAR-10049, 10076 and 10180) exceeds the 95th percentile of its null distribution ($0.015$, $0.0004$ and $0.0007$), significant after Holm correction.
On EMPIAR-10049, the top code has a lower $d_{99}$ than the $K{=}1$ map ($3.47$ vs.\ $3.54$\,\AA) despite a much worse FSC $0.5$ ($5.47$\,\AA), because $d_{99}$ does not separate signal from noise.
On EMPIAR-10076, whether the codes capture its assembly intermediates remains untested.

\begin{figure*}[t]
  \centering
  \includegraphics[width=0.88\textwidth]{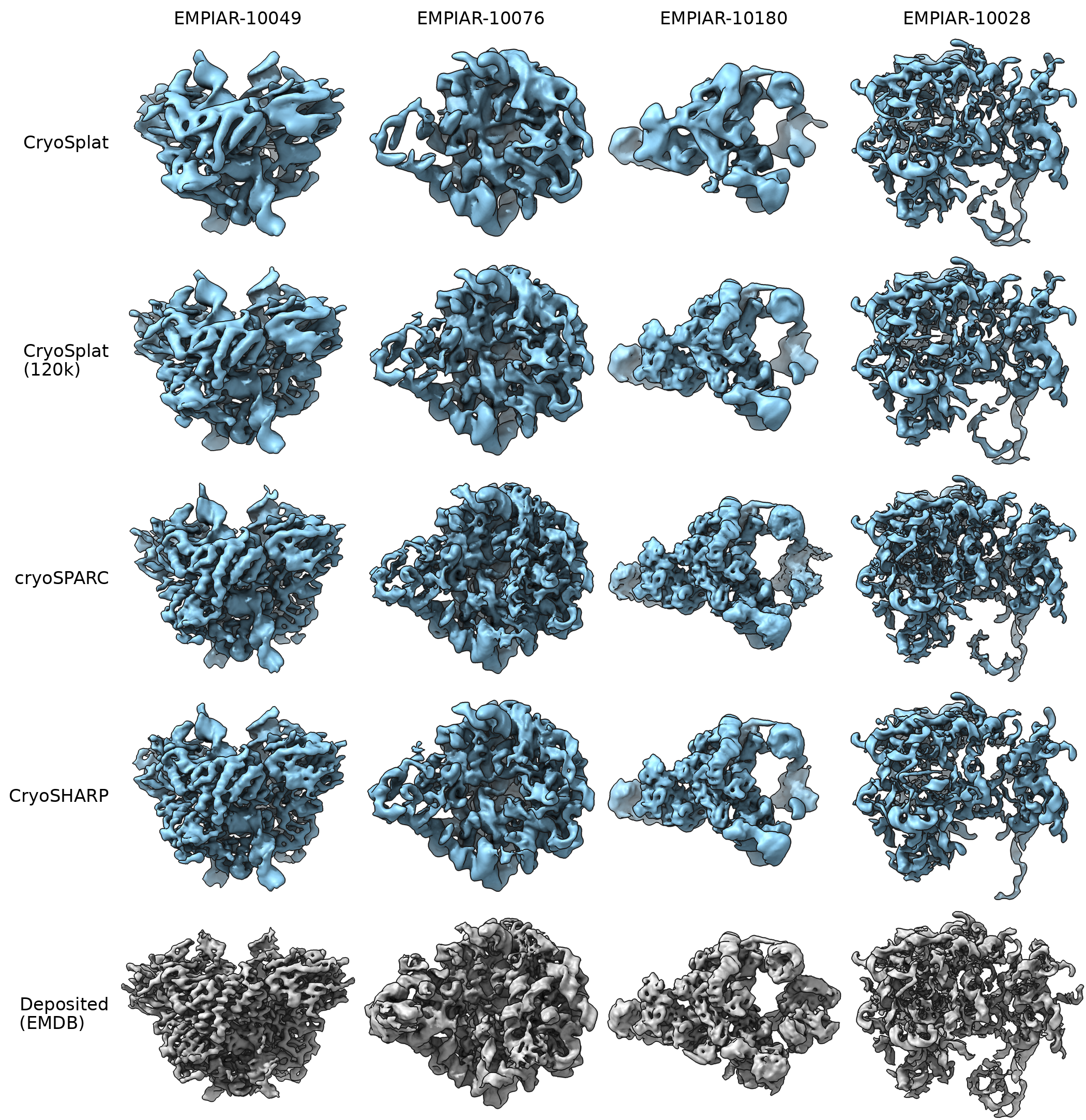}
  \caption{\textbf{Reconstructions on the EMPIAR datasets.} CryoSplat: released configuration. CryoSplat (120k): the Gaussian budget of CryoSHARP. cryoSPARC: homogeneous reconstruction from the same poses. Gray: deposited map, or for EMPIAR-10028 the average of its two deposited half maps.}
  \label{fig:supp-empiar}
\end{figure*}

\section{Qualitative comparison}
\label{sec:supp-qual}

\begin{figure*}[p]
  \centering
  \includegraphics[width=\textwidth,height=0.9\textheight,keepaspectratio]{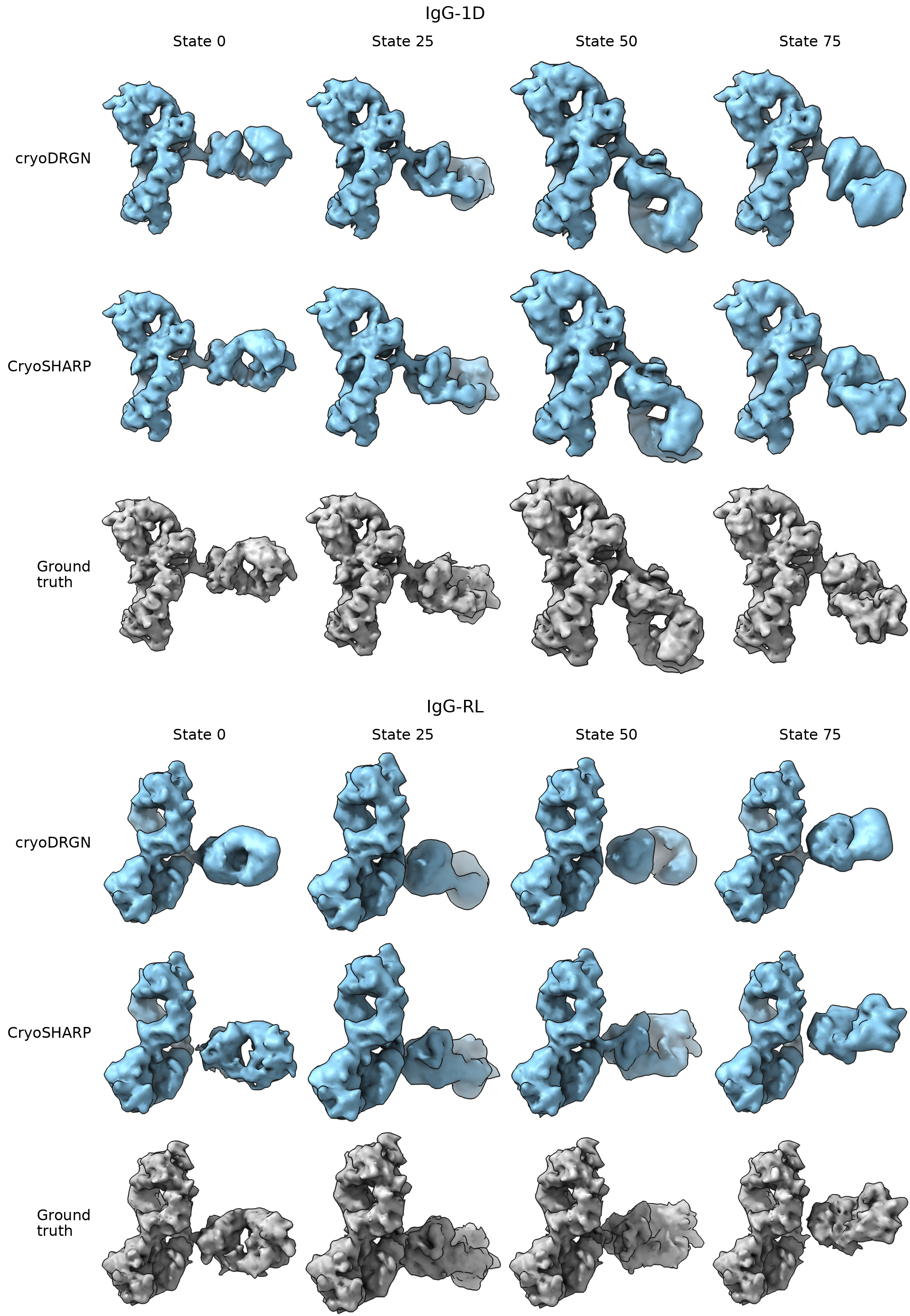}
  \caption{\textbf{Per-state maps on IgG-1D and IgG-RL.} CryoSHARP: map of the representative code of each state. cryoDRGN: our retrained models. Gray: ground truth.}
  \label{fig:supp-cryobench-igg}
\end{figure*}

\begin{figure*}[p]
  \centering
  \includegraphics[width=\textwidth,height=0.9\textheight,keepaspectratio]{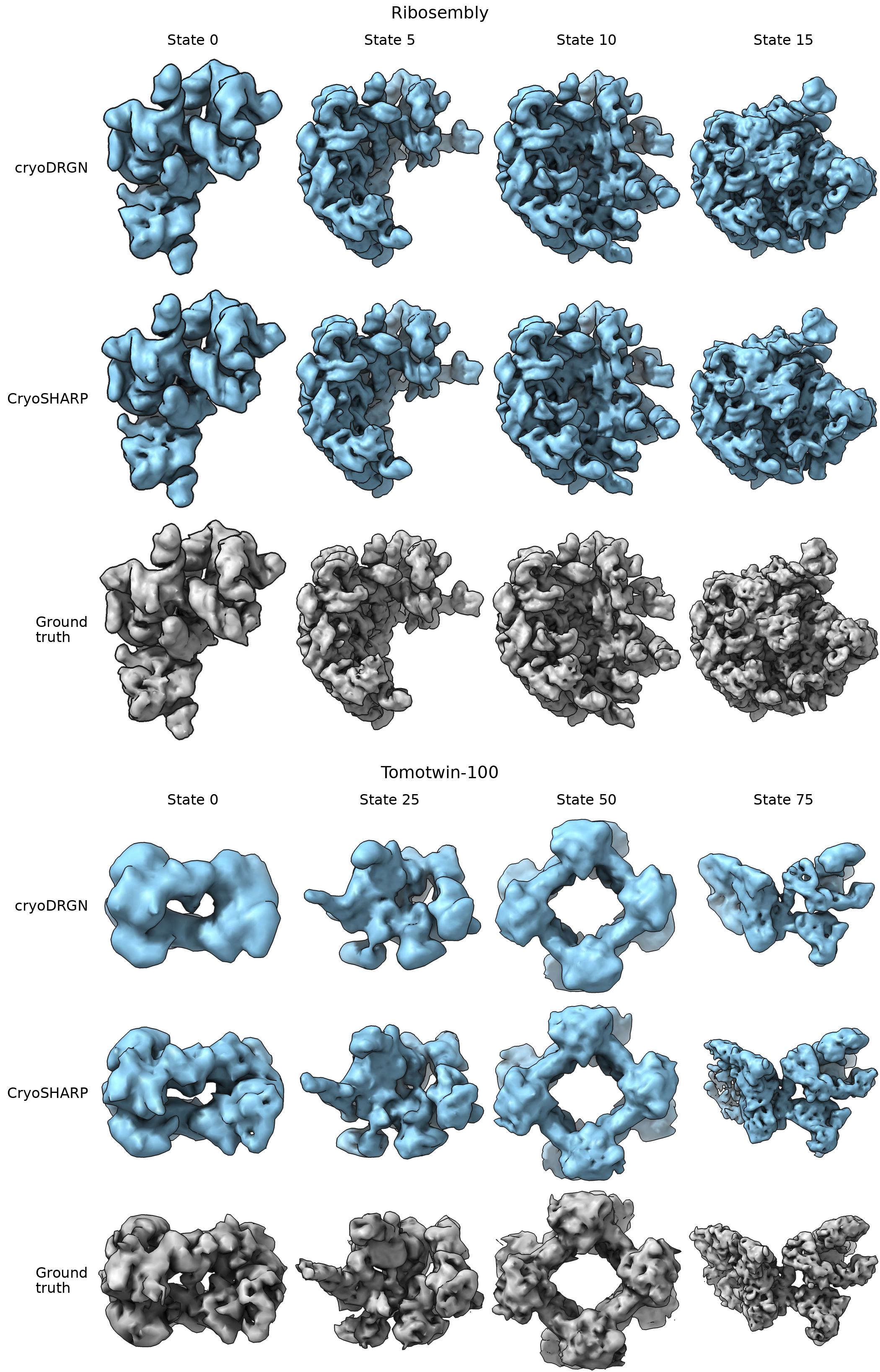}
  \caption{\textbf{Per-state maps on Ribosembly and Tomotwin-100}, as in \cref{fig:supp-cryobench-igg}.}
  \label{fig:supp-cryobench-ribo-tomo}
\end{figure*}

\Cref{fig:supp-empiar,fig:supp-cryobench-igg,fig:supp-cryobench-ribo-tomo} show the maps of all methods, rendered as in \cref{fig:hero}.
On the EMPIAR datasets, all maps of a dataset are low-pass filtered with a transfer of $0.5$ at the map-to-model FSC $0.5$ resolution of CryoSHARP ($3.89$, $7.31$, $9.22$ and $5.54$\,\AA) and contoured to enclose the same volume as the deposited map at its recommended contour.
Because the deposited map of EMPIAR-10028 is strongly sharpened, its reference is the average of the two deposited half maps, contoured to the same volume.
EMPIAR-10076 and 10028 are shown in the handedness of the deposited map.
On CryoBench, all maps are low-pass filtered to $7$\,\AA{} and contoured to enclose the molecular-mass volume of the state ($1.21$\,\AA$^3$/Da), and CryoSHARP shows the map of the representative code of each state (seed 42).
The states follow a fixed rule: 0, 25, 50 and 75, or 0, 5, 10 and 15 on Ribosembly.
In every panel, isolated pieces smaller than 1\% of the largest connected piece are hidden.
Each dataset, and each state of Tomotwin-100, is viewed along the axis of least variance of its reference map.

\end{document}